%% file: arxiv.tex
\documentclass[10pt,twocolumn,letterpaper]{article}

\usepackage[pagenumbers]{cvpr}   %

\input{preamble}
\usepackage{textcomp}  %

\definecolor{cvprblue}{rgb}{0.21,0.49,0.74}
\usepackage[pagebackref,breaklinks,colorlinks,allcolors=cvprblue]{hyperref}
\usepackage[capitalize]{cleveref}

\def\confName{CVPR}
\def\confYear{2027}

\title{Mosaic4D: Ray-Anchored 4D Mesh Generation}

\author{Robin Borth \qquad Matthias Nie{\ss}ner\\
Technical University of Munich\\
{\normalsize\url{https://robinborth.github.io/mosaic4d/}}}

\begin{document}
\twocolumn[{%
  \renewcommand\twocolumn[1][]{#1}%
  \maketitle\vspace{-32pt}%
  \input{assets/teaser/teaser}
}]

\input{sections/0_abstract}

\input{sections/1_intro}
\input{sections/2_related}
\input{sections/3_method}
\input{sections/4_experiments}

\input{sections/5_conclusion}

\clearpage %

\section*{Acknowledgments}
This work was supported by the ERC Consolidator Grant Gen3D (101171131) of Matthias Nie{\ss}ner, the Georg Nemetschek
Institute (GNI) InsAIderKnowledge grant, and by compute resources from the J\"ulich Supercomputing Centre under project
MeshFoundation.

\section*{LLM Usage Statement}
We used generative AI tools in three ways. First, Claude (Anthropic) served as a coding agent that followed detailed,
author-written specifications to implement and run training, evaluation and baseline scripts, including the scripts
that build the figures and tables, and to search the literature. Second, the authors wrote detailed outlines of the
paper and used Claude and ChatGPT (OpenAI) to draft and edit the prose, which the authors then revised over several
iterations. Third, ChatGPT, Codex (OpenAI) and Gemini (Google) generated the input videos, scenes and synthetic objects of
our qualitative examples; these inputs are used neither for training nor for any quantitative evaluation. Image
generation was also used to plan the layout of figures; all figures show our own renderings. The authors reviewed and tested all generated
code; every number in the paper is produced by our own evaluation pipeline and was checked against its source files;
and the authors read and revised all AI-assisted text. We take responsibility for the final content of this work.

{
    \small
    \bibliographystyle{ieeenat_fullname}
    \bibliography{main}
}

\clearpage
\edef\arxivmainpages{\the\value{page}}
\renewcommand{\maketitlesupplementary}{%
  \setcounter{page}{\arxivmainpages}%
  \twocolumn[{\centering\Large\textbf{Supplementary Material}\par\vspace{1.5em}}]}
\appendix
\input{sections/X_suppl}

\end{document}

%% file: preamble.tex
\usepackage{xspace}
\usepackage{booktabs}
\usepackage{tabularx}
\usepackage{multirow}
\usepackage{graphicx}
\usepackage{caption}   %
\usepackage{amsmath}
\usepackage{amssymb}
\usepackage{pifont}
\usepackage{tikz}
\usetikzlibrary{arrows.meta,positioning,fit,backgrounds,calc}

\usepackage{newtxtext}
\usepackage{newtxmath}
\newcommand{\cmark}{\ding{51}}
\newcommand{\xmark}{\ding{55}}

\newcommand{\ours}{Mosaic4D\xspace}
\newcommand{\trellis}{TRELLIS.2\xspace}
\newcommand{\pixalthreed}{Pixal3D\xspace}
\newcommand{\actionmesh}{ActionMesh\xspace}
\newcommand{\sculptfourd}{Sculpt4D\xspace}

\usepackage{array}
\usepackage{colortbl}
\definecolor{staticc}{HTML}{2B6CB0}   %
\definecolor{videoc}{HTML}{C05621}    %
\definecolor{staticbg}{HTML}{EBF4FB}  %
\definecolor{videobg}{HTML}{FDF1E7}   %
\definecolor{oursbg}{HTML}{F2F2F2}    %
\definecolor{grp}{HTML}{4A5568}       %
\definecolor{good}{HTML}{2F855A}
\definecolor{bad}{HTML}{C53030}
\newcolumntype{M}{>{\centering\arraybackslash}m{1.5cm}}

\definecolor{abc}{HTML}{2B6CB0}
\definecolor{tvc}{HTML}{C05621}
\definecolor{abbg}{HTML}{EBF4FB}
\definecolor{tvbg}{HTML}{FDF1E7}
\newcolumntype{N}{>{\centering\arraybackslash}m{1.08cm}}

\newcolumntype{P}{>{\centering\arraybackslash}m{0.80cm}}

\usepackage{placeins}   %

%% file: assets/teaser/teaser.tex
\begin{center}
  \includegraphics[width=\linewidth]{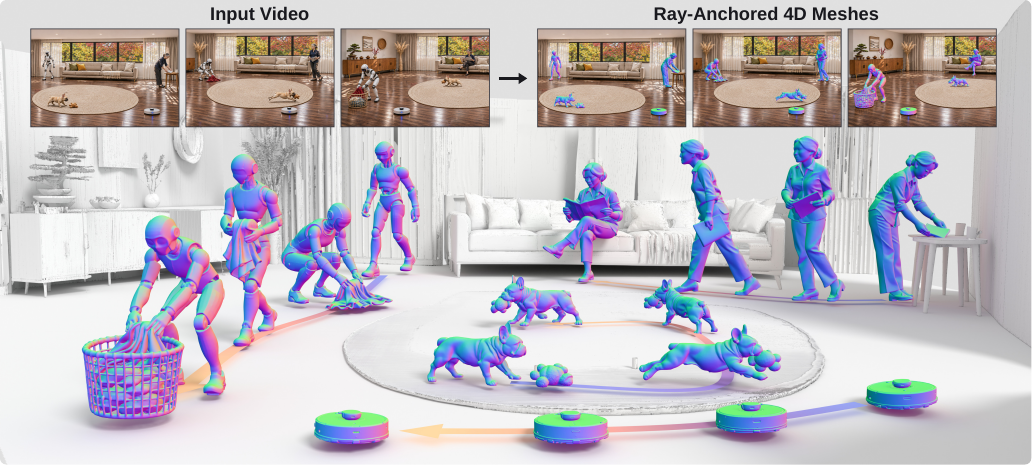}
  \captionof{figure}{\textbf{Ray-anchored 4D generation from a single video.} From a video of a dynamic scene, \ours generates 4D meshes that stay aligned with the input frames (top). Its tight, ray-anchored boxes yield high-quality assets for every moving object, which we place into a reconstructed static scene to form one consistent 4D world (bottom).}
  \label{fig:teaser}
\end{center}
\vspace{0.5em}

%% file: sections/0_abstract.tex
\begin{abstract}
Generating high-quality 4D meshes from video, a key step toward building dynamic virtual worlds, requires a precise
correspondence between each frame's image evidence and the generated geometry. Existing 4D generators generate the
whole sequence in one canonical box, which costs resolution and quality under large translations
and deformations. We introduce \textbf{\ours}, which generates every frame in its own tight box anchored on the frame's camera rays and
solves for the placement of all boxes jointly, so the geometry always projects exactly onto its pixels while the frames
exchange information implicitly in latent space. By design, this per-frame conditioning avoids
inconsistent feature aggregation, remains valid under deformation, and enables single-image, multi-view and dynamic
generation in one unified architecture. We further propose a novel box token from which the model resolves each frame's relative scale, which moves the box along its rays and recovers the object's relative depth; at test time, a ray-anchored box optimization places a tight box around the object. \ours generates high-quality 4D meshes and sets the state of the art on ActionBench and on our new, more challenging Mosaic4DBench with large deformations. Anchored in the input camera, \ours also generates 4D scenes by decomposing a single video into its static part and moving objects.
\end{abstract}

%% file: sections/1_intro.tex
\section{Introduction}
\label{sec:intro}

Generating 4D meshes from videos would let AR/VR and robotics simulation environments be populated with dynamic
content directly from real or generated footage. This is hard: objects translate, turn and deform, so a generator must
accumulate information over many frames while every frame stays faithful to its pixels. Image-to-3D generators now
produce detailed, textured assets from a single
photograph~\cite{xiang2025trellis,xiang2025trellis2,wu2025direct3ds2,zhao2025hunyuan3d,li2025triposg}, and 4D generators
extend them to
videos~\cite{sabathier2026actionmesh,yin2026sculpt4d,li2025ss4d,yenphraphai2025shapegen4d,yenphraphai2026helix4d}, but
high-fidelity 4D meshes require two things at once: the geometry of every frame must follow that frame's pixels, and
all frames must agree. Given an input video, our task is to generate one topology-free mesh per frame in the input camera, which serves downstream tasks such as tracking and 4D scene composition.

Existing 4D generators generate the whole sequence in one object space: a single \emph{sequence box} fixed in advance,
around all frames~\cite{sabathier2026actionmesh,li2025ss4d,yin2026sculpt4d,yenphraphai2025shapegen4d,yenphraphai2026helix4d} or around the first frame~\cite{jiang2026mesh4d,zhang2025gvfd}. They condition on the video through cross-attention to image tokens, so the
correspondence between pixels and geometry has to be learned. To keep the frames consistent, this box must cover every
pose, so a moving object fills only a fraction of it in each frame. This costs resolution, hinders motions with a large
spatial extent, and discards the object's position in the camera.

Pixel-aligned conditioning removes the learned correspondence.
\pixalthreed~\cite{pixal3d2026} lifts image features along camera rays into the voxels of a sparse-voxel generator, so
each voxel reads the features of exactly the pixel it projects to.
For video, however, the information cannot be aggregated in one shared canonical space. Projecting every frame into one shared grid and aggregating the features, as multi-view methods do for static scenes, fails for a deforming object: a fixed voxel receives features of
different surface points in different frames, so no aggregated feature describes it.

We present \ours and \emph{ray-anchored 4D generation}. Every frame is generated in its own \emph{ray-anchored box} on its camera rays and reads only the pixels on these rays, and one shared structure transformer denoises all frames jointly and links them by global attention. Sliding a box along its rays never changes what its voxels see, so the object's depth and scale become one quantity and its translation leaves the generation problem: a box token predicts each frame's relative scale and pad, and the box is optimized at test time. By doing so, the method effectively accumulates information across frames, \eg the back of an object that turns, and is robust to camera changes, while keeping a tight, high-quality generation around each object.

Our per-frame meshes are topology-free, which lets them follow strong deformations and topology changes. This enables downstream tasks: a fixed topology follows by lifting 2D video tracks and combining them with a pretrained deformation network. As every object is a high-quality asset from its own tight ray-anchored box, several objects compose with a static reconstruction into a 4D scene.

We evaluate on ActionBench~\cite{sabathier2026actionmesh} and Mosaic4DBench, a new benchmark of animated objects seen
from a static and an orbiting camera. \ours achieves the best geometry quality and temporal alignment on all of
them; under an orbiting camera, it further reduces the sequence-level error and is the only method whose per-frame accuracy improves as the camera reveals more of the object. Its meshes keep thin, separate parts that other 4D generators blur or merge, and stay consistent on the unseen side, which per-frame generators do not. In summary, our contributions are:
\begin{itemize}
  \item We introduce ray-anchored 4D generation: we anchor every image observation to its own generation box, so each frame stays faithful to its input image, while all frames share and aggregate information in latent space.
  \item We propose a novel box token that resolves each frame's relative scale and depth, and a ray-anchored box optimization that fits a tight box at test time, so quality holds under large trajectories and deformations in real-world videos.
  \item \ours generates high-quality 4D assets that stay consistent under challenging motion and topology changes, outperforming prior 4D generators, and extends to complete 4D scenes from a single video.
\end{itemize}

%% file: sections/2_related.tex
\section{Related Work}
\label{sec:related}
\input{assets/method_overview/method_overview}

\paragraph{3D generation.}
Native 3D generators denoise compact vector
sets~\cite{zhang2023vecset,zhang2024clay,li2025triposg,zhao2025hunyuan3d,hunyuan2025hunyuan3d21} or, like
TRELLIS~\cite{xiang2025trellis}, TRELLIS.2~\cite{xiang2025trellis2}, Direct3D-S2~\cite{wu2025direct3ds2} and
SAM~3D~\cite{sam3d2025}, sparse-voxel latents; with large reconstruction models~\cite{hong2024lrm,xu2024instantmesh},
they see the image through attention to its tokens~\cite{oquab2024dinov2,simeoni2025dinov3}, so the link between pixels
and geometry is learned. Pixel-aligned methods make it explicit by reading features at each point's
projection~\cite{saito2019pifu,yu2021pixelnerf,wang2021ibrnet} or predicting primitives per
pixel~\cite{szymanowicz2024splatter,charatan2024pixelsplat,tang2024lgm,zhang2024gslrm}, and \pixalthreed~\cite{pixal3d2026}
brings this into sparse-voxel generators~\cite{wu2025direct3ds2,xiang2025trellis2}. Multi-view methods aggregate the views of a point into one
canonical space~\cite{yao2018mvsnet,chen2021mvsnerf,yu2021pixelnerf,wang2021ibrnet,pixal3d2026}, which assumes a static
object. In contrast, \ours proposes ray-anchored 4D generation: every frame is generated in its own
ray-anchored box, and the frames are linked only by global attention.

\paragraph{4D generation from video.}
Optimization-based methods fit dynamic representations to the input video by score distillation~\cite{poole2023dreamfusion,jiang2024consistent4d,ren2023dreamgaussian4d,zeng2024stag4d,li2024dreammesh4d}, or to generated multi-view videos~\cite{xie2024sv4d,yao2025sv4d2,wu2025cat4d} or per-frame generations~\cite{chen2025v2m4,litman2026lift4d}. Native 4D
generators~\cite{sabathier2026actionmesh,li2025ss4d,yenphraphai2025shapegen4d,yin2026sculpt4d,yenphraphai2026helix4d,jiang2026mesh4d,zhang2025gvfd}
extend 3D latents along time, but all generate in one object-centric box shared by the sequence, a union
box~\cite{sabathier2026actionmesh,li2025ss4d,yin2026sculpt4d,yenphraphai2025shapegen4d,yenphraphai2026helix4d} or the
first frame's box~\cite{jiang2026mesh4d,zhang2025gvfd}. This box must hold every pose and position, which costs
resolution, and the object's camera placement is recovered afterwards, if at
all~\cite{chen2025v2m4,samuel2026fast4dmesh,gong2025swit4d,litman2026lift4d,wang2025moge2,wang2025vggt}. Per-frame 3D
generators~\cite{sam3d2025,pixal3d2026} instead normalize every frame on its own and lose the relation between frames.
In contrast, \ours generates every frame in a tight box on its camera rays, whose scale and pad a box token
predicts.

\paragraph{Fixed topology and 4D scenes.}
\actionmesh~\cite{sabathier2026actionmesh} deforms a reference mesh; Motion \mbox{3-to-4}~\cite{chen2026motion324},
Mesh4D~\cite{jiang2026mesh4d} and Fast4DMesh~\cite{samuel2026fast4dmesh} also predict a deformation. 2D
tracks~\cite{karaev2024cotracker3,harley2025alltracker} are lifted by depth in dynamic
reconstruction~\cite{wang2024shapeofmotion}, and classical fitting uses embedded deformation graphs~\cite{sumner2007embedded}.
Scene pipelines~\cite{chu2024dreamscene4d,chen2026ovow} estimate object pose and scale after generation. Our meshes
instead lie on their frames' rays, so tracks lift onto them by one ray cast, a learned deformation is only a
regularizer, and a 4D scene reduces to composition.

%% file: assets/method_overview/method_overview.tex
\begin{figure*}[t]
  \centering
  \includegraphics[width=\linewidth]{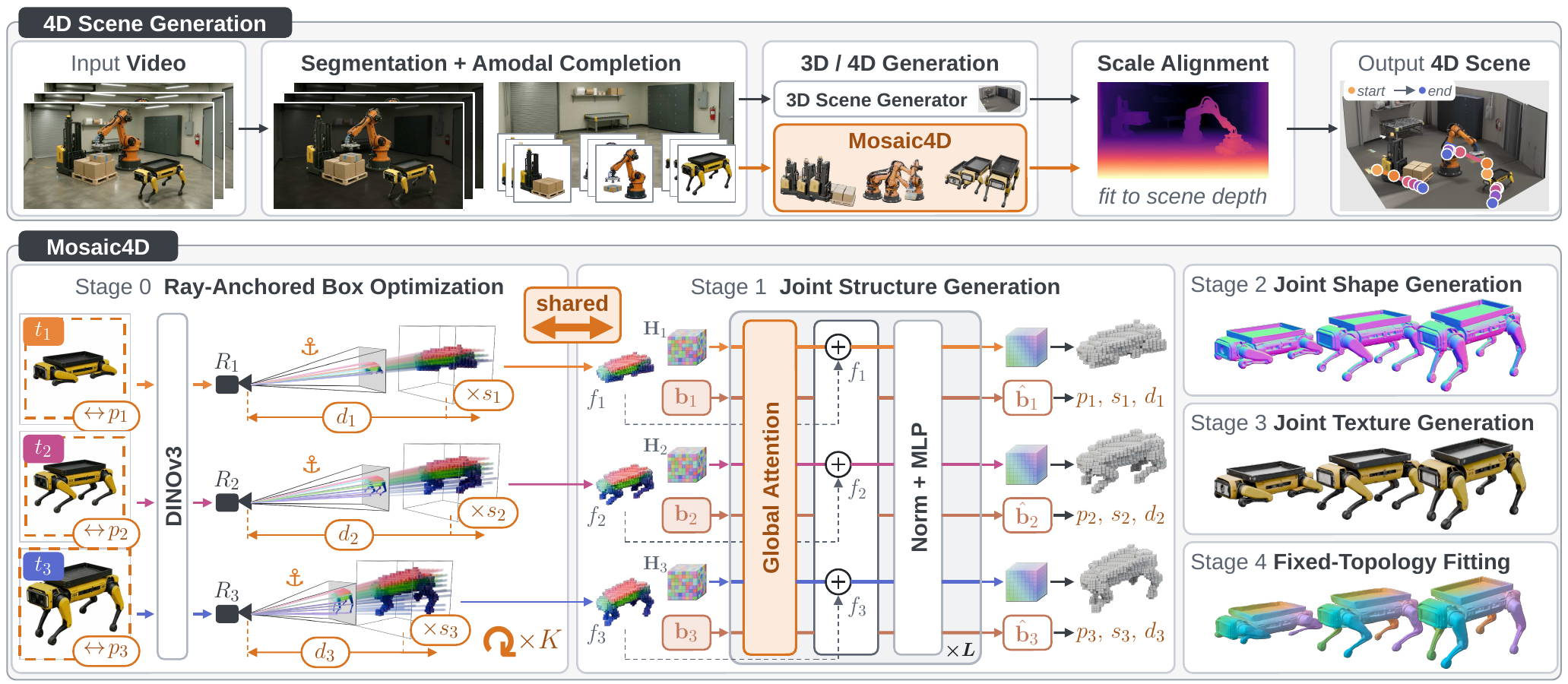}
  \caption{\textbf{Method overview.} \emph{Top:} 4D scene generation. Moving objects are segmented and their occluded parts completed, a 3D scene generator reconstructs the static background, \ours generates the objects one by one, and a scale alignment places them in the scene. \emph{Bottom:} \ours. Each frame's DINOv3 features $f_t = \Phi(I_t)$ are anchored along its camera rays in its own box. First, we perform ray-anchored box optimization (Stage 0): a shared structure transformer jointly denoises the latents and box tokens $\mathbf{b}_t$ of all frames, the box tokens predict the pad $p_t$, relative scale $s_t$ and depth $d_t$, and the box is optimized for $K$ iterations. Then we jointly generate the sparse structure, shape and texture (Stages 1--3), and finally the meshes can be fitted to a single topology (Stage 4).}
  \label{fig:method}
\end{figure*}

%% file: sections/3_method.tex
\section{Method}
\label{sec:method}

After the preliminaries (\cref{sec:method:prelim}), we introduce the foundations of ray anchoring, which gives every frame its own tight generation box on its
camera rays and allows 4D generation (\cref{sec:method:joint}). We then explain how we turn a pretrained 3D foundation model into a joint
ray-anchored 4D generator that denoises all frames together (\cref{sec:method:camera}; \cref{fig:method}). For the
resulting topology-free meshes, we present a simple strategy to fix one topology (\cref{sec:method:topology}), and
finally show how \ours can be utilized to generate 4D scenes (\cref{sec:method:scenes}).

\subsection{Preliminaries: pixel-aligned generation}
\label{sec:method:prelim}
Image-to-3D generators now produce high-quality meshes from a single image. We build on the released TRELLIS.2-based version of
\pixalthreed~\cite{pixal3d2026,xiang2025trellis2}, which generates a sparse structure, a shape and a PBR texture.
Instead of cross-attention, it is pixel-aligned: every voxel token adds the DINOv3 feature~\cite{simeoni2025dinov3} at
the pixel onto which its center projects, $\mathbf{z} + \Phi(I)(\pi(\mathbf{x}))$, which gives sharp, image-faithful
geometry. It is, however, designed for static objects in one canonical space: it does not handle dynamics and has no
notion of sharing information across frames. Ray anchoring keeps this alignment for every frame of a video and links
all frames in one shared generator.

\subsection{Ray-anchored per-frame generation boxes}
\label{sec:method:joint}

Previous 4D generators~\cite{sabathier2026actionmesh,li2025ss4d,yin2026sculpt4d,yenphraphai2026helix4d} generate the
whole sequence in one object-centric canonical box that must hold every pose and position. Our core idea is one tight
box per frame, anchored on the frame's camera rays through the projection, so it only has to be placed along the rays.
This drastically reduces the degrees of freedom, removes rigid-body motion from the generation problem, and handles the
large translations of real-world videos.
Concretely, for frame $t$, let $R_t$ be the minimal rotation that turns the optical axis toward the center of the mask's
bounding box, and $\mathbf{r}'_i$ the ray of silhouette pixel $i \in \mathcal{S}_t$ in this \emph{virtual}
camera. The crop around the silhouette, enlarged by the pad $p_t$, has half field of view $\alpha_t$,
and the generation box sits on the virtual axis at the distance $d_t$ where it fills the crop:
\begin{equation}
  \tan\alpha_t = p_t \max_{i \in \mathcal{S}_t}
  \frac{\max\bigl(|r'_{i,x}|, |r'_{i,y}|\bigr)}{|r'_{i,z}|},\quad d_t = \frac{1}{2\tan\alpha_t}.
  \label{eq:crop}
\end{equation}
A camera-frame point $\mathbf{X}$ then has box coordinates
\begin{equation}
  \mathbf{Q} = s_t R_t^{\top}\mathbf{X} + (0, 0, d_t)^{\top},
  \label{eq:tobox}
\end{equation}
a rotation and a scaling by $s_t$ about the camera center that moves every point along its own ray. The projection is
independent of $s_t$, so every voxel keeps its pixel for any $s_t$.

\paragraph{Scale and data normalization.}
The scale $s_t$ is the only free parameter of the box and couples the object's depth and size. In training,
$s_t = d_t/\bar z_t$ slides the object along its rays until its depth midpoint $\bar z_t$ lies at the box center. At
inference, $\bar z_t$ is unknown, and one frame cannot tell a small near object from a large far one, so only the
ratios $s_u/s_v$ are observable. A per-frame \emph{box token} (\cref{sec:method:camera}) therefore predicts the
log-scale $\lambda_t$ relative to the sequence median, and inverting \cref{eq:tobox} places the mesh $\mathbf{Q}_t$ in
the input camera up to one global scale (\cref{fig:pad_scale}):
\begin{equation}
  \hat{\mathbf{X}}_t = e^{-\lambda_t} R_t \bigl(\mathbf{Q}_t - (0, 0, d_t)^{\top}\bigr).
  \label{eq:inference}
\end{equation}

\input{assets/pad_scale/pad_scale}  %
\paragraph{Ray-anchored box optimization.}
The pad $p_t$ sets how much depth the box covers and must be chosen before generation; an object that extends deeper
is cut off. Multiple frames reveal more of the object, so the joint generator (\cref{sec:method:camera}) can recover its
depth extent: the box token predicts the log-ratio $\hat q_t$ by which the pad should change toward the target $p^\ast_t$, the smallest pad whose box contains all visible surface points with a
two-voxel margin. A new pad slides the box along the rays and never changes which pixel a voxel reads, so we optimize
it at test time: from $p_t^{(0)} = 1.2$, one denoising step from noise reads $\hat q_t$, and every frame is re-cropped,
\begin{equation}
  p_t^{(n+1)} = \max\bigl(p_t^{(n)} \exp \hat q_t^{(n)},\ 1.07\bigr).
  \label{eq:refine}
\end{equation}
Each re-crop frames the object better and refines the next prediction; after $K$ iterations, every frame has a tight
box, and we proceed with the full generation (\cref{tab:pad_refinement}).

\input{assets/qualitative_main/qualitative_main_fig}  %
\subsection{Joint ray-anchored 4D generation}
\label{sec:method:camera}
One shared sparse-structure generator denoises all frames together with their box tokens, so the boxes and the geometry
come from the same model. Following previous 4D
generators~\cite{sabathier2026actionmesh,li2025ss4d,yin2026sculpt4d,yenphraphai2025shapegen4d,yenphraphai2026helix4d},
we link the frames with global attention in latent space. However, instead of a global cross-attention to the image,
we add each frame's pixel projections directly onto its latent tokens and resolve the ray-anchored boxes with a novel
\emph{box token}. Each frame $t$ contributes its box token $\mathbf{b}_t$, which embeds the frame's DINOv3 class token and $\log d_t$.
In every block, each of its $N_t$ active voxel tokens $\mathbf{z}_{t,j}$ receives the ray-anchored condition
(\cref{sec:method:prelim}) of its own frame.
\begin{align}
  \mathbf{b}_t &= \mathrm{MLP}\bigl(\Phi_{\text{cls}}(I_t), \log d_t\bigr), \label{eq:projection}\\
  \mathbf{H}_t &= \bigl[\mathbf{b}_t;\, \mathbf{z}_{t,1}, \dots, \mathbf{z}_{t,N_t}\bigr]. \label{eq:tokenset}
\end{align}
The blocks alternate between \emph{frame-wise} attention within each $\mathbf{H}_t$, as pretrained, and \emph{global}
attention over all frames $[\mathbf{H}_1, \dots, \mathbf{H}_T]$, which lets the box tokens compare the frames to resolve
their scales. On the box-token outputs $\hat{\mathbf{b}}_t$, a scale head $g$ predicts pairwise log-ratios $\hat r_{uv}$
and a pad head $\psi$ predicts $\hat q_t = \psi(\hat{\mathbf{b}}_t)$, with a Huber loss $\rho$:
\begin{align}
  \hat r_{uv} &= \log(d_u/d_v) + g(\hat{\mathbf{b}}_u, \hat{\mathbf{b}}_v) - g(\hat{\mathbf{b}}_v, \hat{\mathbf{b}}_u),
  \label{eq:scalehead_main}\\
  \mathcal{L}_{\text{scale}} &= \textstyle\sum_{u \neq v} \rho\bigl(\hat r_{uv} - \log(s_u/s_v)\bigr),
  \label{eq:scale}\\
  \mathcal{L}_{\text{pad}} &= \textstyle\sum_t \rho\bigl(\hat q_t - \log(p^\ast_t/p_t)\bigr).
  \label{eq:pad}
\end{align}
We fine-tune with $\mathcal{L}_{\text{flow}} + 0.1\,(\mathcal{L}_{\text{scale}} + \mathcal{L}_{\text{pad}})$, with the
flow-matching loss $\mathcal{L}_{\text{flow}}$ and random training pads.

\paragraph{H-RoPE.}
The pretrained 3D-RoPE~\cite{su2024roformer} gives tokens of different frames at the same voxel identical phases, so
global attention cannot tell frames apart. Helix4D~\cite{yenphraphai2026helix4d} adds a temporal RoPE (T-RoPE) that
rotates a band of rotary pairs by $\omega_k t$, which imposes an order. We propose the Hadamard RoPE (H-RoPE), which
replaces this temporal band with orthogonal codes: frame $t$ rotates $16$ of the $64$ pairs by $0$ or $\pi$ following a
Hadamard row $\mathbf{h}_t \in \{\pm1\}^{16}$, assigned in random order. Any two frames differ in exactly half of the
pairs, so the code is order-free, and videos, unposed views and rigid multi-view objects share one model. This allows
us to pre-train our model on large-scale object datasets (\cref{tab:rope}).

\paragraph{Shape and texture.}
The shape and texture transformers generate all frames jointly in the same way (Stages 2 and 3). Full global attention
matters most in the sparse structure, which resolves depth and scale (\cref{tab:rope}); shape and texture refine placed
geometry, so we window their global attention for efficiency and memory, as in~\cite{yenphraphai2026helix4d,li2025ss4d}.

\subsection{Fixed-topology fitting}
\label{sec:method:topology}
The meshes of \cref{sec:method:camera} are topology-free. To fix one topology, one can deform one source mesh with a
deformation network~\cite{sabathier2026actionmesh}. However, with our ray-anchored meshes, we can directly use powerful
2D trackers~\cite{karaev2024cotracker3,harley2025alltracker} to obtain sparse 3D correspondences on the topology-free
meshes: each track lifts along its ray onto the source mesh and onto the generated mesh of every frame. These
correspondences set up the optimization: we deform the source vertices $\mathbf{V}_t$ through all frames by jointly minimizing
\begin{equation}
  \textstyle\sum_t \bigl( E_{\text{track}} + w_d E_{\text{data}} + w_p E_{\text{prior}} \bigr),
  \label{eq:topology}
\end{equation}
with the track term $E_{\text{track}} = \sum_m \rho(\|\mathbf{y}_m(\mathbf{V}_t) - \mathbf{x}_{t,m}\|)$ between each
lifted anchor $\mathbf{y}_m$ on the source mesh and its target $\mathbf{x}_{t,m}$ on the generated mesh, the
point-to-plane data term $E_{\text{data}} = \sum_i (\mathbf{n}_i^{\top}(\mathbf{v}_i - \mathbf{c}_i))^2$, and the prior
$E_{\text{prior}} = \|\mathbf{V}_t - \hat{\mathbf{V}}_t\|^2$ toward the deformation network's prediction
$\hat{\mathbf{V}}_t$.

\subsection{4D scene generation}
\label{sec:method:scenes}
Dynamic scenes contain several objects that move far through the image, which no single object-centric box can cover.
Building on the ray-anchored per-frame boxes, which follow each object along its rays and handle large translations,
\ours generates every object directly in the input camera, so a 4D scene reduces to composing objects. We therefore
propose a simple pipeline for 4D scene generation from a single video. First, SAM~3~\cite{carion2025sam3} segments every
moving object and the background, and a powerful inpainting network completes occluded parts on pixel-aligned crops
(amodal completion). GenRecon~\cite{schmid2026genrecon} then generates the static part of the scene, and \mbox{Mosaic4D}
generates the moving objects one by one. As their depth is only relative, VGGT-$\Omega$~\cite{wang2026vggtomega} finally
aligns the scale of every object with the scene and places it in the room, yielding the 4D scene
(\cref{sec:exp:scenes}), optionally with a fixed topology (\cref{sec:method:topology}).

%% file: assets/pad_scale/pad_scale.tex
\begin{figure}[t]
  \centering
  \includegraphics[width=\linewidth]{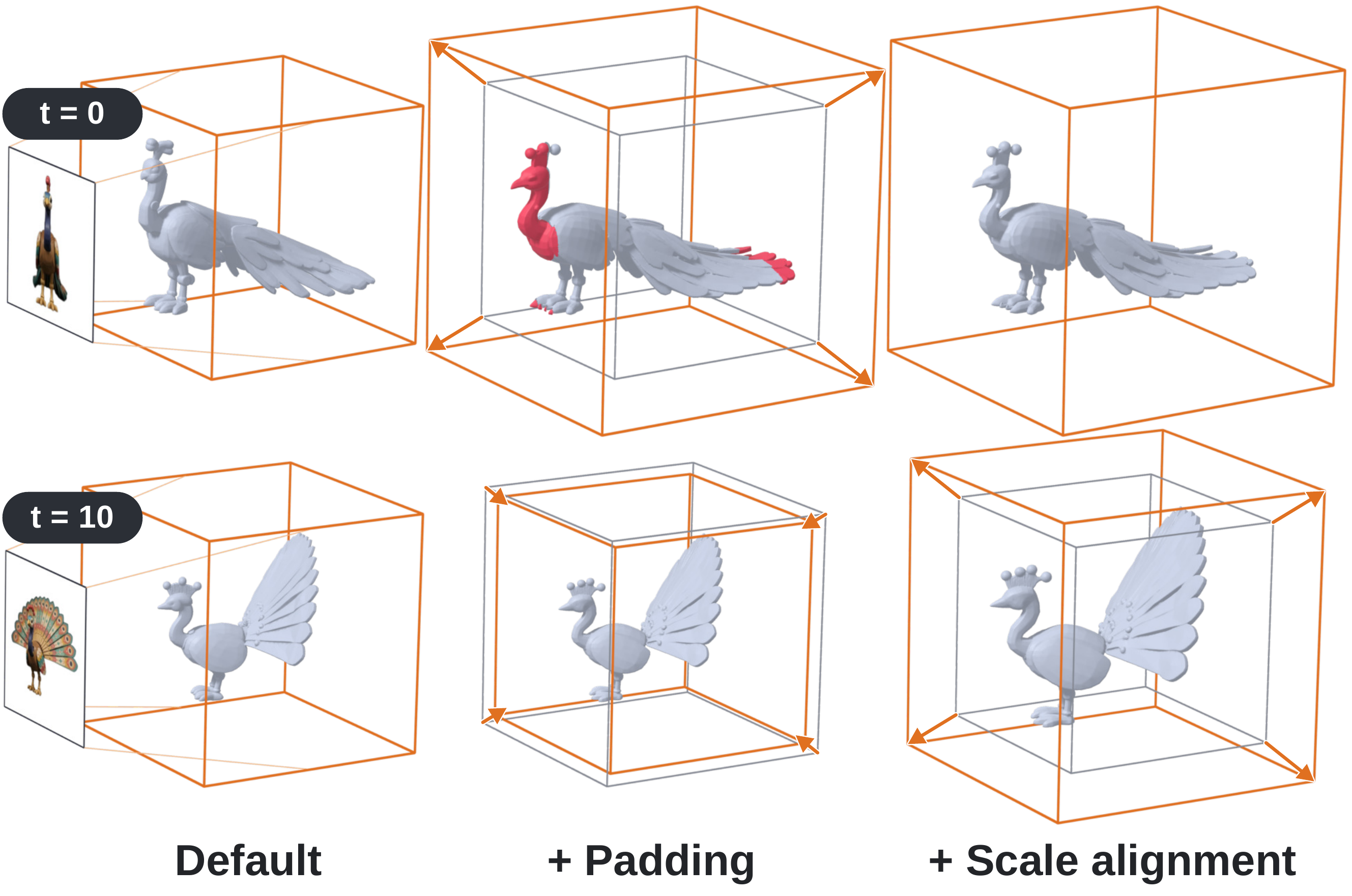}
  \caption{\textbf{Predicted pad and scale.} With the default pad, the box clips the peacock in depth; the predicted pad grows the box and recovers it (red), and the predicted scale aligns all frames.}
  \label{fig:pad_scale}
\end{figure}

%% file: assets/qualitative_main/qualitative_main_fig.tex
\begin{figure*}[t]
  \centering
  \includegraphics[width=\textwidth]{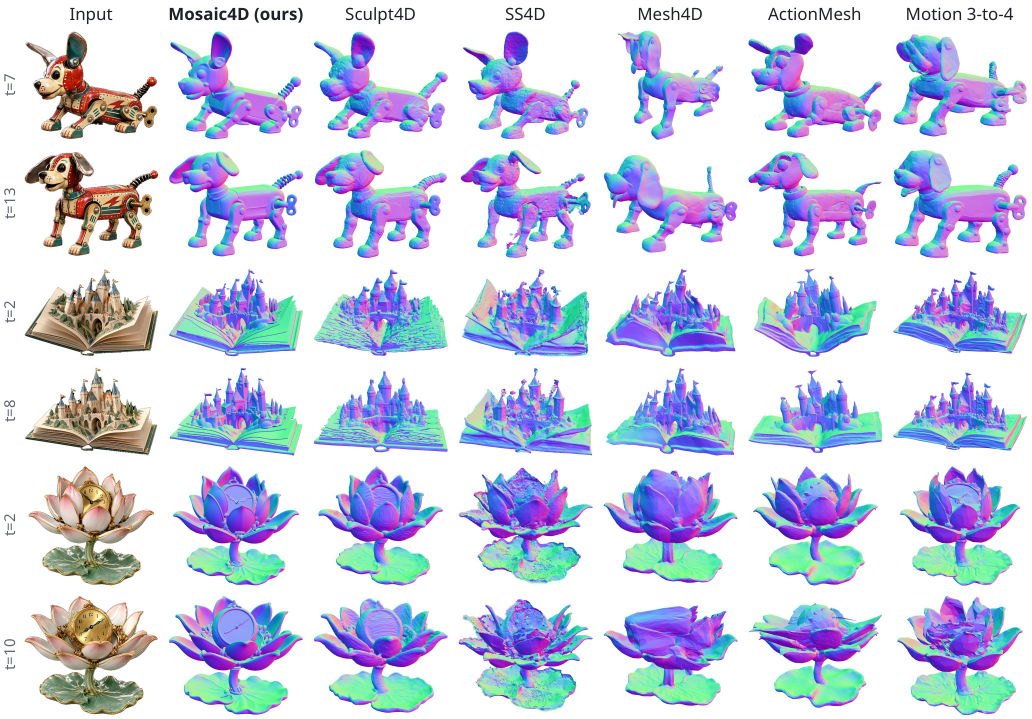}
  \caption{\textbf{Qualitative comparison with 4D generators.} Generated videos at two time steps, seen from the input view. \ours keeps thin, separate parts such as the dog's key, the castle spires and the clock inside the petals, which the baselines blur or merge.}
  \label{fig:qualitative_main}
\end{figure*}

%% file: sections/4_experiments.tex
\section{Experiments}
\label{sec:exp}

\label{sec:exp:setup}
\input{tables/main_benchmark}  %
\input{tables/rope_ablation}  %
\paragraph{Datasets.}
We train on about $10$k animated Objaverse objects~\cite{deitke2023objaverse}, rendered in camera space from static and
orbiting cameras, and on \emph{Rigid HQ}, a larger set of high-quality static objects rendered from varying cameras with
rigid-body motions, \ie multi-view objects. We evaluate on ActionBench~\cite{sabathier2026actionmesh}, with
$128$~\mbox{animated} \mbox{objects} rendered for $16$ frames from a static camera, and on our \emph{Mosaic4DBench}
(M4DB), which follows the same design with $128$ high-quality animated objects from TexVerse~\cite{zhang2025texverse},
disjoint from our training data, rendered for $16$ frames from a static camera and from a camera that orbits the object. Qualitative results use DAVIS~\cite{pont2017davis} and generated videos.

\input{assets/agg_closeup/agg_closeup}  %
\paragraph{Metrics.}
We follow the protocol of ActionBench on both benchmarks. The Chamfer distance CD-3D aligns every frame to the ground
truth independently and measures per-frame shape; CD-4D keeps the first frame's alignment for the whole sequence and so
also penalizes drift. Voxel IoU ($64^3$) measures volume overlap, normal consistency (NC) the agreement of surface
normals, and F1 at $\tau{=}0.02$ the share of surface points that are close in both directions. On the orbiting split, we first undo the camera rotation.

\paragraph{Training.}
Our final model fine-tunes the sparse-structure generator of \pixalthreed for $50$k iterations on four NVIDIA GH200 GPUs with AdamW and a
learning rate of $2\cdot10^{-5}$. We further fine-tune the shape stage at resolutions $512$ and $1024$ and the
texture stage at $1024$ for joint generation, for $20$k, $10$k and $10$k iterations with a learning rate of $10^{-5}$.
The ablation models are trained for $20$k iterations and use the shape generator of \pixalthreed. Sampling uses $25$ steps with classifier-free guidance of $3$,
and all methods are evaluated with the same inputs and protocol.

\paragraph{Baselines.}
We compare against the per-frame image-to-3D generators \trellis~\cite{xiang2025trellis2} and
\pixalthreed~\cite{pixal3d2026}, and against the fixed-topology 4D generators Motion
\mbox{3-to-4}~\cite{chen2026motion324}, \actionmesh~\cite{sabathier2026actionmesh} and Mesh4D~\cite{jiang2026mesh4d}
and the topology-free \sculptfourd~\cite{yin2026sculpt4d} and SS4D~\cite{li2025ss4d}.  All methods receive the same $16$ masked frames and run with their released checkpoints.

\input{assets/qualitative_scene/qualitative_scene}  %
\subsection{Comparison with the state of the art}
\label{sec:exp:sota}
\Cref{tab:baselines} shows that \ours achieves the best geometry quality (CD-3D) and the best temporal alignment
(CD-4D) on every benchmark, both topology-free and with a fixed topology, where our fitted meshes keep this lead over
\actionmesh and Mesh4D. On the more challenging, high-quality objects of Mosaic4DBench, the lead grows further.
Qualitatively, \ours generates visibly sharper geometry and keeps the object's identity consistent over time, while the
baselines lose thin parts such as the dog's key or the castle spires (\cref{fig:qualitative_main}).
\input{tables/ablation_box_block}  %
Under the orbiting camera, \ours is the only method whose geometry improves over the static camera.
Finally, per-frame \pixalthreed completes every frame on its own, so the unseen side changes over time, whereas \ours
aggregates information across frames and stays temporally consistent (\cref{fig:agg_closeup}).

\subsection{Ablations}
\label{sec:exp:ablation}

\paragraph{Ray-anchored box.}
\input{tables/ablation_box_opt}  %
\Cref{tab:normalization} compares three generation boxes: a \emph{sequence box}, one box around the union of all
frames as in previous 4D generators; a \emph{per-frame cube}, which normalizes the object in every frame on its own as
in \pixalthreed; and our \emph{ray-anchored box}. The per-frame cube and the ray-anchored box differ only in the data
normalization: in ours, the scale is tied to the depth along the rays, whereas in the cube it only resizes the object.
For objects with large translation, the sequence box must hold the whole trajectory and wastes resolution, so the
per-frame cube gives lower per-frame errors (CD-3D) but, normalizing every frame on its own, worse temporal alignment
(CD-4D). Aligning the cube with a constant median depth helps, a monocular depth prior does not. Predicting the relative
scale also helps the cube, but since its scale is not tied to depth, it cannot recover the depth alignment and stays
behind in CD-4D. In our ray-anchored box, the predicted relative scale places every frame consistently: it is best in
both CD-3D and CD-4D, comes close to ground-truth depth, and gains most on objects with large translation. Ray-anchored box optimization then fits each box
in depth (\cref{tab:pad_refinement}): the few frames that need a much larger pad improve in both metrics, while all
other frames stay unchanged or improve slightly, and a single iteration already gives the best overall sequence-level
error.

\input{assets/qualitative_davis/qualitative_davis}  %
\paragraph{H-RoPE and training data.}
In \cref{tab:rope}, without a frame code (3D-RoPE), the frames drift, since tokens at the same position in different
frames can no longer be told apart. On video alone, the ordered T-RoPE and our H-RoPE are on par in quality. The
order-free H-RoPE lets us additionally train on richer, unordered data such as rigid multi-view objects (Rigid HQ),
which improves both codes; with it, H-RoPE gives the best temporal alignment (CD-4D) and the best multi-view generation,
as the richer data helps the box tokens learn scale and depth across frames. Restricting global attention to a window
of three frames hurts every metric.

\paragraph{Fixed-topology fitting.}
\input{tables/fixed_topology}  %
In \cref{tab:fixed_topology}, on M4DB static, one mesh is deformed through each clip. Compared with the \actionmesh
deformation alone, lifting the 2D tracks improves tracking of the observed surface points (lower EPE, higher
PCK@8), and the fit also improves overall consistency in CD-3D and CD-4D. The same fit applies to per-frame
\pixalthreed meshes, but stays far behind ours, since a fit cannot repair inconsistent frames. On real videos, the fit
links our meshes into dense correspondences that hold across large articulations (\cref{fig:qualitative_davis}).

\subsection{Downstream application: 4D scene generation}
\label{sec:exp:scenes}
With the simple pipeline of \cref{sec:method:scenes}, we generate 4D scenes directly from a video
(\cref{fig:qualitative_scene}). Since every deformable object is decoupled from the scene and generated in its own
ray-anchored box, each object reaches the full asset quality of \ours in geometry and texture, while the alignment
places it consistently in the scene. In both generated videos, the objects are complete, keep fine geometry and
texture, and stay aligned with the input. The decomposition also lets us add
or remove objects without regenerating the others.

%% file: tables/main_benchmark.tex
\begin{table*}[t]
  \centering
  \caption{\textbf{Comparison with the state of the art.} Per-frame 3D generators (top) and 4D generators (middle) on ActionBench and Mosaic4DBench (M4DB) with a static and an orbiting camera; fixed topo.: the output keeps one mesh topology for the whole clip.}
  \label{tab:baselines}
  \scriptsize
  \setlength{\tabcolsep}{3.87pt}  %
  \renewcommand{\arraystretch}{1.05}
  \begin{tabular}{@{}lcccccc ccccc ccccc@{}}
    \toprule
    &  & \multicolumn{5}{c}{\textbf{ActionBench}} & \multicolumn{5}{c}{\textbf{M4DB static}} & \multicolumn{5}{c}{\textbf{M4DB orbit}} \\
    \cmidrule(lr){3-7} \cmidrule(lr){8-12} \cmidrule(lr){13-17}
    \textbf{Method} & Fixed topo. & CD-3D$\downarrow$ & CD-4D$\downarrow$ & IoU$\uparrow$ & NC$\uparrow$ & F1$\uparrow$ & CD-3D$\downarrow$ & CD-4D$\downarrow$ & IoU$\uparrow$ & NC$\uparrow$ & F1$\uparrow$ & CD-3D$\downarrow$ & CD-4D$\downarrow$ & IoU$\uparrow$ & NC$\uparrow$ & F1$\uparrow$ \\
    \midrule
    \trellis~\cite{xiang2025trellis2} & \xmark & 0.054 & 0.177 & 0.679 & 0.760 & 0.590 & 0.076 & 0.342 & 0.533 & 0.638 & 0.475 & 0.078 & 0.368 & 0.518 & 0.633 & 0.457 \\
    \pixalthreed~\cite{pixal3d2026} & \xmark & 0.048 & 0.160 & 0.703 & 0.775 & 0.612 & 0.060 & 0.285 & 0.609 & 0.674 & 0.546 & 0.066 & 0.321 & 0.584 & 0.662 & 0.515 \\
    \midrule
    Motion 3-to-4~\cite{chen2026motion324} & \cmark & 0.065 & 0.108 & 0.633 & 0.743 & 0.490 & 0.093 & 0.216 & 0.504 & 0.626 & 0.374 & 0.103 & 0.328 & 0.458 & 0.598 & 0.332 \\
    \actionmesh~\cite{sabathier2026actionmesh} & \cmark & 0.055 & 0.086 & 0.674 & 0.771 & 0.552 & 0.081 & 0.177 & 0.530 & 0.643 & 0.417 & 0.090 & 0.312 & 0.491 & 0.619 & 0.373 \\
    \sculptfourd~\cite{yin2026sculpt4d} & \xmark & 0.048 & 0.136 & 0.711 & 0.789 & 0.606 & 0.065 & 0.266 & 0.601 & 0.674 & 0.494 & 0.071 & 0.294 & 0.575 & 0.659 & 0.465 \\
    Mesh4D~\cite{jiang2026mesh4d} & \cmark & 0.060 & 0.104 & 0.645 & 0.758 & 0.511 & 0.097 & 0.222 & 0.474 & 0.626 & 0.359 & 0.105 & 0.391 & 0.444 & 0.608 & 0.328 \\
    SS4D~\cite{li2025ss4d} & \xmark & 0.052 & 0.076 & 0.615 & 0.729 & 0.571 & 0.069 & 0.133 & 0.512 & 0.618 & 0.469 & 0.070 & 0.264 & 0.507 & 0.615 & 0.458 \\
    \midrule
    \textbf{\ours} & \xmark & \textbf{0.037} & \textbf{0.055} & \underline{0.757} & \textbf{0.802} & \underline{0.698} & \textbf{0.044} & \textbf{0.088} & \textbf{0.683} & \textbf{0.705} & \textbf{0.656} & \textbf{0.041} & \textbf{0.132} & \textbf{0.696} & \textbf{0.714} & \textbf{0.681} \\
    \quad + fixed topology & \cmark & \textbf{0.037} & \underline{0.060} & \textbf{0.759} & \textbf{0.802} & \textbf{0.699} & \underline{0.048} & \underline{0.094} & \underline{0.660} & \underline{0.688} & \underline{0.631} & \underline{0.047} & \underline{0.148} & \underline{0.659} & \underline{0.683} & \underline{0.637} \\
    \bottomrule
  \end{tabular}
\end{table*}

%% file: tables/rope_ablation.tex
\begin{table}[t]
  \centering
  \caption{\textbf{H-RoPE and training data.} Video only or + Rigid HQ; multi-view: 4 views of frame 1.}
  \label{tab:rope}
  \scriptsize
  \setlength{\tabcolsep}{1.7pt}
  \renewcommand{\arraystretch}{1.25}
  \newcommand{\gc}{\color{black!45}}
  \newcommand{\gh}[1]{\multicolumn{9}{@{}l}{\color{grp}\scriptsize\textit{#1}}}
  \begin{tabularx}{\linewidth}{@{}X*{7}{c}@{\hspace{6pt}}c@{}}
    \toprule
     & \multicolumn{2}{c}{\scriptsize\textbf{ActionBench}}
     & \multicolumn{3}{c}{\scriptsize\textbf{M4DB orbit}}
     & \multicolumn{3}{c}{\scriptsize\textbf{M4DB multi-view}} \\
    \cmidrule(lr){2-3} \cmidrule(lr){4-6} \cmidrule(lr){7-9}
    \mbox{\textbf{Frame code}} & \mbox{\scriptsize CD-3D$\downarrow$} & \mbox{\scriptsize CD-4D$\downarrow$}
      & \mbox{\scriptsize CD-3D$\downarrow$} & \mbox{\scriptsize CD-4D$\downarrow$} & \mbox{\scriptsize F1$\uparrow$}
      & \mbox{\scriptsize CD-3D$\downarrow$} & \mbox{\scriptsize IoU$\uparrow$} & \mbox{\scriptsize F1$\uparrow$} \\
    \midrule
    \gh{Video data} \\
    3D-RoPE & 0.0391 & 0.0698 & 0.0472 & 0.1482 & 0.625 & 0.0509 & 0.647 & 0.600 \\                               %
    T-RoPE  & \textbf{0.0375} & 0.0640 & 0.0421 & 0.1343 & 0.664 & 0.0440 & 0.694 & 0.652 \\                      %
    H-RoPE  & 0.0382 & \underline{0.0600} & 0.0423 & 0.1347 & 0.666 & 0.0431 & 0.693 & 0.658 \\                   %
    \mbox{\gc \enspace+\,$w{=}3$ attn.} & \gc 0.0393 & \gc 0.0680 & \gc 0.0474 & \gc 0.1525 & \gc 0.629 & \gc 0.0485 & \gc 0.668 & \gc 0.618 \\  %
    \midrule
    \gh{+ Rigid HQ data} \\
    T-RoPE  & \underline{0.0378} & 0.0603 & \underline{0.0412} & \underline{0.1342} & \underline{0.672} & \underline{0.0412} & \underline{0.712} & \underline{0.675} \\  %
    \textbf{H-RoPE} & 0.0382 & \textbf{0.0589} & \textbf{0.0410} & \textbf{0.1341} & \textbf{0.677} & \textbf{0.0397} & \textbf{0.721} & \textbf{0.691} \\  %
    \bottomrule
  \end{tabularx}
\end{table}

%% file: assets/agg_closeup/agg_closeup.tex
\begin{figure}[t]
  \centering
  \includegraphics[width=\linewidth]{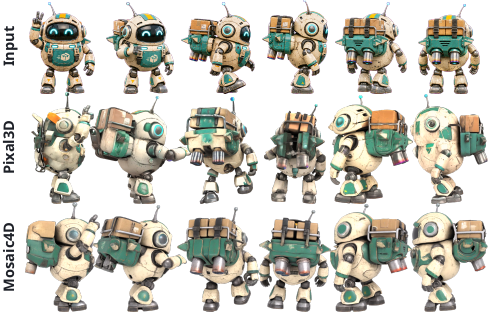}
  \caption{\textbf{Per-frame vs.\ joint generation.} Seen from the side, per-frame \pixalthreed invents a different unseen side in every frame, while \ours keeps it consistent over time.}
  \label{fig:agg_closeup}
\end{figure}

%% file: assets/qualitative_scene/qualitative_scene.tex
\begin{figure*}[tp]
  \centering
  \includegraphics[width=\linewidth]{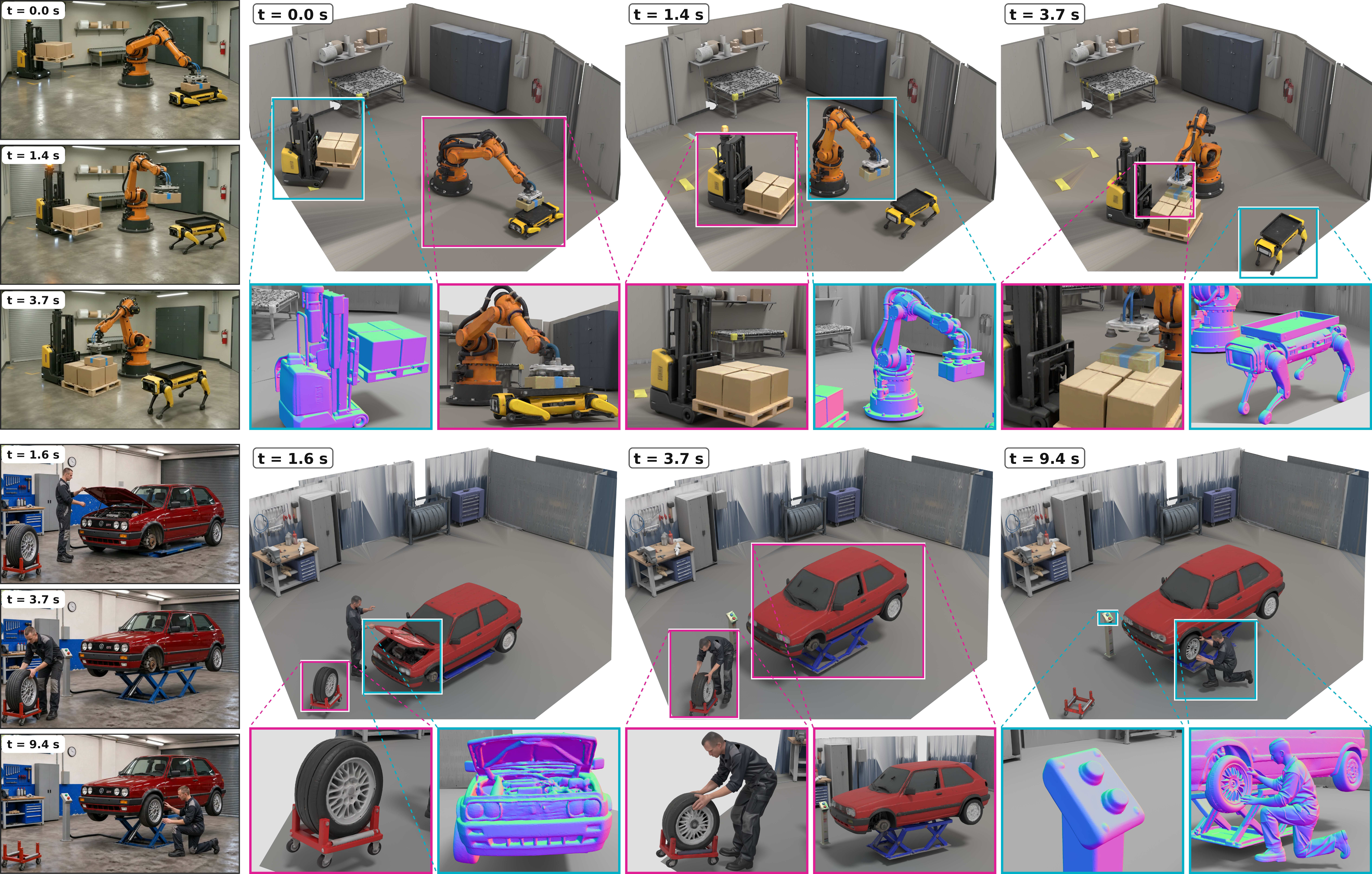}
  \caption{\textbf{4D scene generation from a single video.} For each of two videos, input frames (left) and the composed 4D scene at three time steps, with textured close-ups (magenta) and surface normals (cyan). Zoom in to see the full asset quality.}
  \label{fig:qualitative_scene}
\end{figure*}

%% file: tables/ablation_box_block.tex
\begin{table}[t]
\centering
  \caption{\textbf{Ray-anchored box.} On M4DB orbit. Transl.: moving ${\geq}$ half their size; Size: ${>}30\%$ resized frames.}
  \label{tab:normalization}
  \scriptsize
  \setlength{\tabcolsep}{1.6pt}
  \providecommand{\og}[1]{\textcolor{gray}{#1}}
  \begin{tabularx}{\columnwidth}{@{}l*{6}{>{\centering\arraybackslash}X}@{}}
    \toprule
     & \multicolumn{2}{c}{All} & \multicolumn{2}{c}{Transl.\ $\geq 0.5$} & \multicolumn{2}{c}{Size $> 30\%$} \\
    \cmidrule(lr){2-3} \cmidrule(lr){4-5} \cmidrule(l){6-7}
    Box, scale & CD-3D$\downarrow$ & CD-4D$\downarrow$ & CD-3D$\downarrow$ & CD-4D$\downarrow$ & CD-3D$\downarrow$ & CD-4D$\downarrow$ \\
    \midrule
    \multicolumn{7}{@{}l}{\textbf{Sequence box} \textit{(union of all frames)}} \\
    \quad default & \underline{0.051} & 0.246 & 0.046 & 0.586 & 0.052 & 0.278 \\
    \midrule
    \multicolumn{7}{@{}l}{\textbf{Per-frame cube} \textit{(object normalized per frame, as Pixal3D)}} \\
    \quad default & 0.060 & 0.325 & 0.045 & 0.863 & 0.059 & 0.326 \\
    \quad median depth & 0.059 & 0.192 & 0.042 & 0.498 & 0.058 & 0.196 \\
    \quad depth prior & 0.062 & 0.360 & 0.046 & 0.546 & 0.069 & 0.390 \\
    \quad scale head & 0.059 & \underline{0.168} & 0.042 & \underline{0.404} & 0.058 & \textbf{0.167} \\
    \midrule
    \multicolumn{7}{@{}l}{\textbf{Ray-anchored box} \textit{(crop frustum, scale tied to depth, \ours)}} \\
    \quad default & 0.053 & 0.416 & 0.038 & 0.452 & 0.063 & 0.571 \\
    \quad median depth & \textbf{0.048} & 0.179 & \underline{0.032} & 0.486 & \textbf{0.047} & 0.191 \\
    \quad depth prior & 0.052 & 0.375 & 0.036 & 0.580 & 0.060 & 0.408 \\
    \quad \textbf{scale head} & \textbf{0.048} & \textbf{0.150} & \textbf{0.031} & \textbf{0.309} & \underline{0.048} & \underline{0.183} \\
    \quad \og{GT oracle} & \og{0.048} & \og{0.136} & \og{0.031} & \og{0.300} & \og{0.047} & \og{0.140} \\
    \bottomrule
  \end{tabularx}
\end{table}

%% file: tables/ablation_box_opt.tex
\begin{table}[t]
\centering
  \caption{\textbf{Box optimization.} CD-3D / CD-4D on M4DB static after $K$ re-crops, by the ground-truth pad $p^*_t$; fixed: padding $1.2$.}
  \label{tab:pad_refinement}
  \scriptsize
  \setlength{\tabcolsep}{4.5pt}
  \begin{tabular*}{\linewidth}{@{}l@{\extracolsep{\fill}}cccc@{}}
    \toprule
    Crop pad & all & $p^*_t \le 1.5$ & $1.5 < p^*_t \le 1.8$ & $p^*_t > 1.8$ \\
    \midrule
    fixed & 0.044 / 0.088 & 0.044 / 0.087 & 0.062 / 0.137 & 0.055 / 0.127 \\
    \midrule
    $K{=}1$ & 0.044 / \textbf{0.084} & \textbf{0.043} / \textbf{0.084} & 0.058 / 0.130 & 0.053 / 0.099 \\
    $K{=}2$ & \textbf{0.043} / 0.085 & \textbf{0.043} / \textbf{0.084} & 0.057 / 0.125 & 0.054 / 0.099 \\
    $K{=}3$ & \textbf{0.043} / 0.085 & \textbf{0.043} / \textbf{0.084} & \textbf{0.056} / \textbf{0.123} & 0.051 / 0.097 \\
    $K{=}4$ & \textbf{0.043} / 0.087 & \textbf{0.043} / 0.086 & \textbf{0.056} / 0.126 & \textbf{0.049} / \textbf{0.093} \\
    \bottomrule
  \end{tabular*}
\end{table}

%% file: assets/qualitative_davis/qualitative_davis.tex
\begin{figure}[t]
  \centering
  \includegraphics[width=\linewidth]{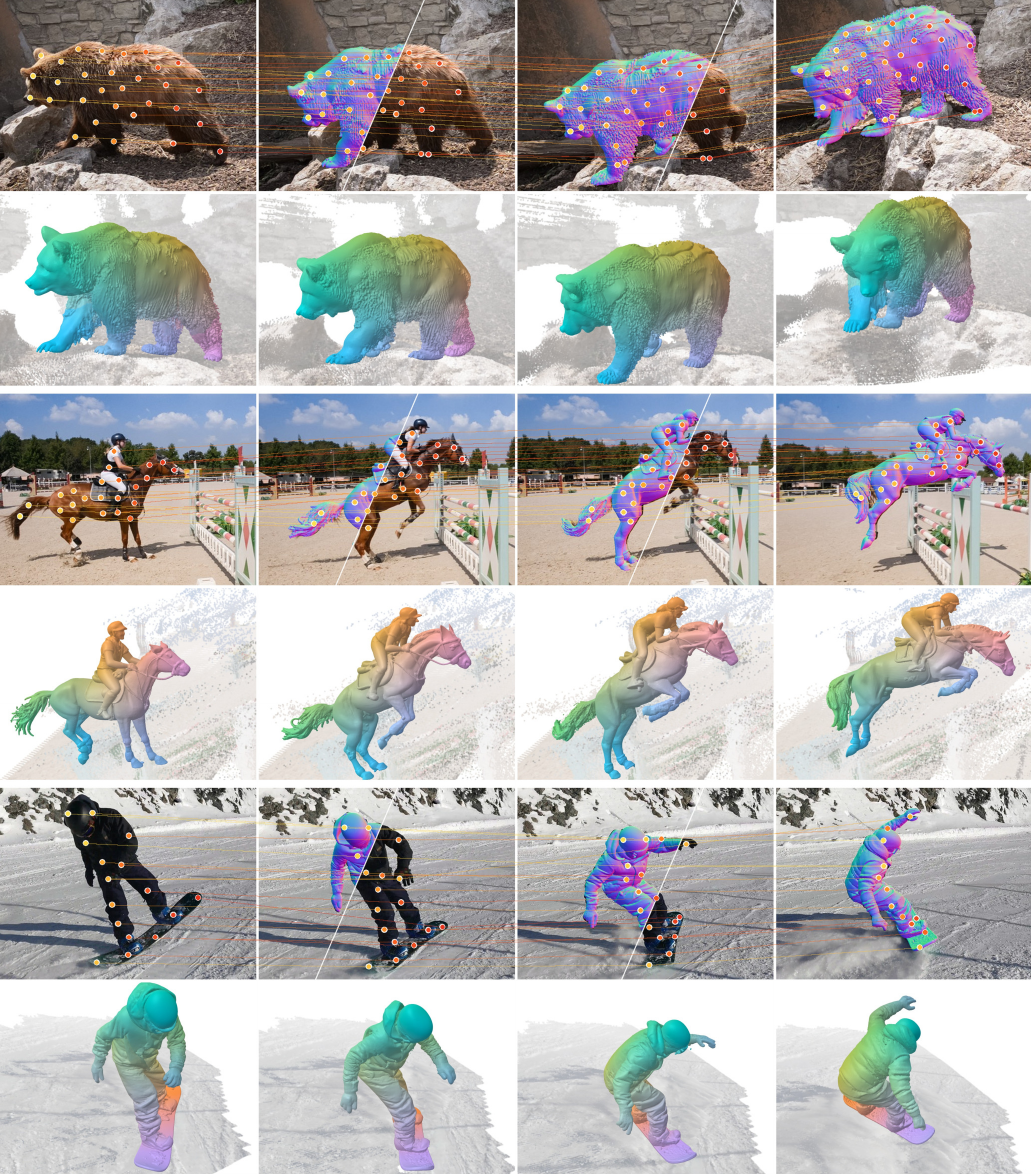}
  \caption{\textbf{Real-world tracking.} DAVIS frames with 2D tracks and fitted meshes (top); novel view with consistent correspondences (bottom). Colors mark the same surface point in every frame.}
  \label{fig:qualitative_davis}
  \vspace{-7pt}%
\end{figure}

%% file: tables/fixed_topology.tex
\begin{table}[t]
  \centering
  \caption{\textbf{Fixed-topology fitting} on M4DB static. CD-M: motion Chamfer; EPE: endpoint error (px); PCK@8: EPE below $8$\,px.}
  \label{tab:fixed_topology}
  \footnotesize
  \setlength{\tabcolsep}{2.4pt}
  \begin{tabular}{l ccc cc}
    \toprule
    Method & CD-3D$\downarrow$ & CD-4D$\downarrow$ & CD-M$\downarrow$ & EPE$\downarrow$ & PCK@8$\uparrow$ \\
    \midrule
    \pixalthreed per frame       & 0.060 & 0.285 & -- & -- & -- \\
    \quad + \actionmesh            & 0.065 & 0.296 & 0.679 & 9.05 & 57.9\% \\
    \quad + our fit               & 0.062 & 0.287 & 0.667 & 7.27 & 70.8\% \\
    \midrule
    \ours per frame              & \textbf{0.044} & \textbf{0.088} & -- & -- & -- \\
    \quad + \actionmesh            & 0.052 & 0.106 & 0.310 & 7.79 & 66.2\% \\
    \quad + our fit               & 0.048 & 0.094 & \textbf{0.301} & \textbf{5.22} & \textbf{76.4\%} \\
    \bottomrule
  \end{tabular}
\end{table}

%% file: sections/5_conclusion.tex
\section{Conclusion}
\label{sec:conclusion}

\ours shows that 4D mesh generation does not need a shared object space. Joint ray-anchored generation places every
frame in its own box on its camera rays by a predicted relative scale and an optimized pad. Global attention links
the frames, so information accumulates across frames and camera changes. \ours generates 4D meshes with the best geometry quality and temporal alignment on all benchmarks. Beyond the
benchmarks, a simple extension gives a consistent topology on real-world videos. \ours also extends to the scene
level: from a generated video, it composes complete 4D scenes in which every 4D mesh keeps its full quality, a step
toward dynamic virtual worlds.

\paragraph{Limitations and future work.}
On real videos, \ours relies on object masks, a focal-length estimate and an inpainting model for occluded objects.
Fixed-topology fitting can fail where no track constrains the surface, such as the back of an object, and cannot
represent parts that split or merge. Generating whole 4D scenes jointly is a natural
next step and would remove the dependence on amodal completion and let interacting objects, such as a hand and the box it carries, inform each other's shape and motion.

%% file: sections/X_suppl.tex
\clearpage
\setcounter{page}{1}
\maketitlesupplementary
\setcounter{table}{0}\renewcommand{\thetable}{S\arabic{table}}
\setcounter{figure}{0}\renewcommand{\thefigure}{S\arabic{figure}}
\setcounter{section}{0}\renewcommand{\thesection}{\Alph{section}}
\setcounter{equation}{0}\renewcommand{\theequation}{S\arabic{equation}}

This supplement adds the mathematical details of \ours that the main paper leaves out, including the amodal
completion and the windowing for long clips (\cref{sec:supp:method}), the training (\cref{sec:supp:training}) and the
evaluation (\cref{sec:supp:eval}), and further visual results (\cref{sec:supp:visual}).

\FloatBarrier
\section{Method details}
\label{sec:supp:method}
\subsection{Ray-anchored boxes}
\label{sec:supp:box}\label{sec:supp:token}\label{sec:supp:pad}
This section completes the box of \cref{sec:method:joint}, in the order in which the pipeline builds it. We use camera
coordinates looking down $-z$, focal length $F$, image size $W\times H$ and the principal point at the image center.
Each frame is first re-rendered so that the object sits at the center of the crop: with $(u_c, v_c)$ the center of the
mask's bounding box in frame $t$, the virtual camera looks along
$\mathbf{c}_t = F^{-1}(u_c - W/2,\, -(v_c - H/2),\, -F)^{\top}$, $R_t$ is the minimal rotation without roll (no rotation about
the viewing direction) that maps the optical axis $-\mathbf{e}_z$, with $\mathbf{e}_z$ the unit vector along $z$, onto
$\mathbf{c}_t$, and re-rendering through it is a homography of the frame, resampled to $512^2$.
The distance $d_t$ of \cref{eq:crop} then places the unit generation box so that its mid-plane exactly fills this crop.
What remains free is the scale $s_t$. In training it depends only on the object's size: with
$w_t$ the object's larger physical extent parallel to the image plane,
\begin{equation}
  s_t \approx \frac{1}{p_t\, w_t},
  \label{eq:supp_smeaning}
\end{equation}
so it stays constant when a rigid object moves in depth, and the ratio $s_m/s_n$ of two frames $m$ and $n$ compares the object's padded size in
the two frames, which the network can infer from all frames jointly. At test time, the predicted pairwise log-ratios of
\cref{eq:scalehead_main} are therefore reduced to one log-scale per frame, relative to the median frame,
\begin{equation}
  \lambda_t = \frac{1}{T}\sum_{n}\hat r_{tn} - \operatorname*{median}_m \frac{1}{T}\sum_{n}\hat r_{mn},
  \label{eq:supp_logscale}
\end{equation}
which places every box through \cref{eq:inference}. The only camera parameter this needs is $F$, which we take as the
median of the per-frame MoGe-2~\cite{wang2025moge2} estimates.

The scale and pad heads read the layer-normalized box token $\hat{\mathbf b}_t$ after the last block: $g$ in
\cref{eq:scalehead_main} is a two-layer MLP (width $512$, last layer zero-initialized), and the pad head $\psi$ is an MLP
of the same form. The pad target $p_t^\ast$ keeps a \mbox{two-voxel} margin on each side at $64^3$, \ie $4$ of the $64$
voxels, so $p_t^\ast \geq 1/(1-4/64) \approx 1.07$, the floor of the box optimization in \cref{eq:refine}. Each of its iterations costs the same as one
sparse-structure step.

\subsection{H-RoPE}
\label{sec:supp:hrope}
H-RoPE marks which tokens share an image without imposing an order, so we can train on rigid multi-view data (Rigid HQ), handle multi-view scenarios without a time axis, and share anchor frames across the windows of long clips (\cref{sec:supp:long}).
In contrast, \mbox{T-RoPE}, introduced by Helix4D~\cite{yenphraphai2026helix4d} and compared in \cref{tab:rope}, rotates
a band of rotary pairs by the frame index, which ties attention to $t_m - t_n$; dropping this order introduces no noticeable
temporal inconsistency while enabling the benefits above.
To build such order-free codes, H-RoPE reuses part of the rotary embedding that already acts inside every attention
head of the transformer: each head has $128$ feature dimensions, grouped into $64$ two-dimensional pairs that are rotated
before the query--key product. The 3D RoPE~\cite{su2024roformer} of \pixalthreed uses $21$ pairs per spatial axis,
rotated by $c_a\,\omega_j$ with $\omega_j = 10000^{-j/21}$ for the voxel coordinate $c_a \in \{0,\dots,15\}$; since
$3 \times 21 = 63$, the remaining pair is a padding pair that is never rotated. H-RoPE takes the five lowest-frequency pairs per axis and
the padding pair as a frame band $\mathcal{B}$ ($|\mathcal{B}| = 16$), removes their spatial phase, and in the global
blocks rotates band pair $k$ of every token of frame $t$, including its box token, by
$\phi_{t,k} = \tfrac{\pi}{2}(1 - h_{t,k})$, \ie by $\pi$ where $h_{t,k} = -1$. The code $\mathbf{h}_t$ is a row of the $16\times16$
Sylvester--Hadamard matrix; its rows are $\pm1$ vectors that are
mutually orthogonal, so any two codes agree in exactly $8$ of their $16$ entries. For a query of frame $m$ and a
key of frame $n$, the band adds $\beta_{mn} = \sum_{k \in \mathcal{B}} \mathbf{q}_k^{\top} R(\phi_{n,k} -
\phi_{m,k})\, \mathbf{k}_k$ to their attention logit, where $R(\phi_{n,k} - \phi_{m,k}) = h_{m,k} h_{n,k}\,\mathbf{I}$:
\begin{equation}
  \beta_{mn} =
  \begin{cases}
    \sum_{k \in \mathcal{B}} \mathbf{q}_k^{\top}\mathbf{k}_k, & m = n,\\[2pt]
    \sum_{k \in \mathcal{B}^{+}_{mn}} \mathbf{q}_k^{\top}\mathbf{k}_k - \sum_{k \in \mathcal{B}^{-}_{mn}} \mathbf{q}_k^{\top}\mathbf{k}_k, & m \neq n,
  \end{cases}
  \label{eq:supp_hrope}
\end{equation}
where $\mathcal{B}^{+}_{mn}$ and $\mathcal{B}^{-}_{mn}$ are the eight band pairs on which the two codes agree and
the eight on which they disagree. Within an image, all $16$ band terms
reinforce each other, whereas between two images eight are added and eight subtracted, so whatever the
band terms share cancels. The band thus raises attention between tokens of the same image and carries no information
about the order or distance of different images. For every sample, distinct rows
are drawn at random and redrawn at every sampler step. Since $16$ dimensions admit at most $16$ mutually orthogonal
codes, more images need codes with a small but equal overlap. We therefore also allow rotations by $\pi/2$ and $3\pi/2$: adding the same pattern of angles from
$\{0, \tfrac{\pi}{2}, \pi, \tfrac{3\pi}{2}\}$ to the angles $\phi_{t,k}$ of all $16$ Hadamard codes gives another set of
$16$ mutually orthogonal codes, and we keep only patterns whose codes overlap every code chosen so far by exactly $4$
of $16$ (mutually unbiased bases). This yields $8$ bases, \ie $128$ codes with overlap $0$ within a basis and $4$ of
$16$ across bases, so all pairs of images stay nearly equally distinguishable. In $\beta_{mn}$, the rotation
$R(\phi_{n,k} - \phi_{m,k})$ is then a multiple of $\pi/2$ instead of a sign. We also train with these $128$ codes: samples with more than $16$ images, in our case $20$ (four views
plus $16$ frames), draw their codes from them.

\subsection{Image conditioning and joint attention}
\label{sec:supp:arch}\label{sec:supp:raja}
Most image-to-3D and 4D generators condition the 3D latent by cross-attention from the voxels to all image tokens, as
\trellis~\cite{xiang2025trellis2} and 4D
generators~\cite{yenphraphai2026helix4d,sabathier2026actionmesh,yin2026sculpt4d,li2025ss4d} do, so every
voxel has to learn where in the image to look. \ours instead lets each voxel read the image feature at the pixel it
projects to, and generates the frames jointly. The structure transformer has $1.34$B parameters and $30$ blocks of
width $1536$; each frame has the $16^3 = 4096$ tokens of the sparse-structure latent. The blocks alternate between
frame-wise attention, within one frame, and global attention over all frames ($15$ global blocks); compared with global
attention in every block, we noticed no drop in quality from this alternation, while it reduces the computation. To
isolate how much each of the two choices matters, \cref{tab:supp_aggregation_mech} compares cross-attention with
ray-anchored projection, each with per-frame and with joint generation, and otherwise identical models. The
ray-anchored, joint design of \ours is best in every column, with the largest gains under the orbiting camera.
\input{tables/variants/supp_aggregation_compact}

\subsection{Amodal completion}
\label{sec:supp:scenepipe}
Because the ray-anchored projection keeps every voxel faithful to the pixel it projects to, \ours also reproduces what
the input does not show: a part hidden by an occluder stays missing in the generated mesh, as also observed for
\pixalthreed~\cite{pixal3d2026}. Occlusion-aware generators such as Amodal3R~\cite{wu2025amodal3r} address this inside
the 3D model; we instead complete the images before generation (\cref{sec:method:scenes}). This suits a method that stays
faithful to its input: \ours only has to follow the completed image, while inventing the hidden parts is left to
image-editing and inpainting foundation models. We use the image-generation
tool of the OpenAI Codex CLI (one edit per call at $1024^2$), which we found to complete occluded objects remarkably
well. Dedicated video amodal completion and video inpainting models (Diffusion-VAS~\cite{chen2025diffusionvas},
TACO~\cite{lu2025taco}, Wan-VACE~\cite{jiang2025vace}) did not reach the quality we need in our experiments, whereas image
editing did.

\begin{figure}[t]
  \centering
  \includegraphics[width=\linewidth]{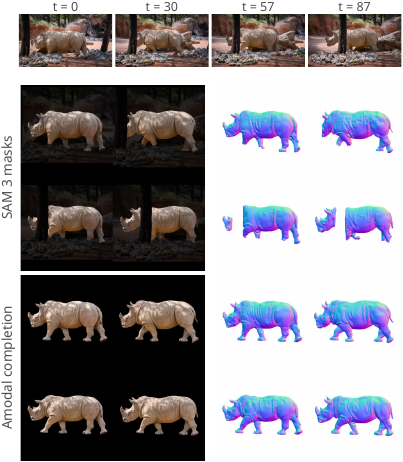}
  \caption{\textbf{Amodal completion on DAVIS \emph{rhino}.} Top: the four input frames, in which a tree
    trunk occludes the rhino. Below, every panel is a $2\times2$ grid of these frames in reading order.
    \emph{SAM~3 masks} (upper row): the visible rhino, here shown with the scene darkened as it enters the image edit, and
    the reconstruction of \ours from the SAM~3 crops, which splits the body in the last two frames. \emph{Amodal
    completion} (lower row): the output of a single image edit and the reconstruction of \ours from it, whole in every
    frame.}
  \label{fig:supp_amodal}
\end{figure}

Editing each frame on its own, however, does not keep the completion consistent over time. We therefore crop four frames
around the object, place the crops as the tiles of one $2\times2$ grid and complete them in a single edit, so that the
model sees all four frames at once and completes them consistently. For longer clips, every further grid keeps already
completed tiles as references, so that a part completed once, such as the head of the rhino in \cref{fig:supp_amodal},
is propagated to the remaining frames. In each crop the object is shown at full brightness and the rest of the scene is
darkened to $20\%$, which tells the model what belongs to the object and what occludes it. Because the edit sees the full input image, with
the scene only darkened, rather than a SAM~3 cut-out, it also recovers fine details that a SAM~3
mask~\cite{carion2025sam3} would cut away. The crop around the object is also enlarged beyond its visible extent, to the object's typical size in
neighboring frames, so that parts leaving the frame, such as a hand moving out of view, are completed as well. We use this completion for all real-world and scene-generation results; in all
comparisons, including the video, the baselines receive the same completed images as \ours for a fair comparison.
\Cref{fig:supp_amodal} shows the effect on the DAVIS
\emph{rhino}, whose body is cut by a tree trunk: without completion, \ours reconstructs the two visible parts; with
completion, the body is whole in every frame. All real-world examples share the following generic prompt; the prompts of the scene videos follow the same
structure:

\begin{quote}\footnotesize\itshape
``Edit the attached image. It is a 2x2 grid of four 512x512 crops from one video, in temporal order (left to right, top to bottom), showing the SAME moving object. The object is shown at full brightness; the rest of the scene is shown very dark, only as context. Produce exactly this image: same 1024x1024 size, same 2x2 layout, the object in every tile at EXACTLY the same position, scale and pose (pixel-aligned; do not move, rescale, rotate, reframe or crop anything). Make the object complete: restore every part that is hidden by other things in the scene or cut off by the segmentation, so that nothing is missing, and continue its shape and its motion naturally and consistently from tile to tile. Remove the entire background and every occluding object: everything outside the object must be pure black (0,0,0). Render the object super sharp, highly detailed and photorealistic, with identical colours, materials and textures in all four tiles. Add nothing new: no new objects, no shadows, no floor, no text.''
\end{quote}

\subsection{Long clips}
\label{sec:supp:long}
\ours is trained on up to $20$ images per pass, while real videos often have many more frames, such as the $96$ and
$240$ frames of the scenes in \cref{fig:qualitative_scene}. To extend it, the unchanged model runs on windows of at most
$16$ frames that all contain the same $4$ anchor frames spread over the clip, with one focal length for the whole clip.
Because H-RoPE carries no order, the anchors are simply further images in every window. The log-scales of the windows are
chained through the shared anchors, and in the shape and texture stages the anchors receive the same noise in every
window, so that all windows agree on them. Placement needs nothing extra: every box is ray-anchored to its own frame, so
each frame stays on the object and is positioned in the camera independently of the window it belongs to; only the
relative scale is passed on through the anchors. Since the window size is fixed, attention is quadratic only within
each window and the total cost grows linearly with the clip length. This approach allows us to generate consistent meshes
over more than $100$ frames.

\subsection{Fixed-topology fitting}
\label{sec:supp:topology}
The optional fit of \cref{sec:method:topology} deforms a source mesh through the per-frame generations along 2D tracks
lifted onto the meshes. It suits articulated and deforming objects whose parts remain visible and trackable, as in
\cref{tab:fixed_topology}. Like any fixed-topology representation, it cannot represent changes of topology, such as parts
that separate or merge, or several objects in contact; for such sequences, the per-frame meshes of \ours remain the
output.

\FloatBarrier
\section{Training details}
\label{sec:supp:training}
\subsection{Training datasets}
\label{sec:supp:data}
\paragraph{Animated objects.}
We start from a curated list of animated Objaverse objects~\cite{deitke2023objaverse}, keep the $16$ frames that
deform most and discard objects that barely deform. This leaves $9{,}705$ objects for training. Each animation is rendered for $16$ frames at $512^2$ with Blender Cycles from one camera per object (direction
from a low-discrepancy sphere sequence with a random offset, field of view $10^\circ$--$70^\circ$, distance such that the
whole animation fills the frame). Each training clip has $20$ images: four views of the first frame and the
$16$ frames from a static or an orbiting camera. Every frame is cropped
to its virtual camera with the fixed pad $1.2$, the exact pad $p_t^\ast$ or a jittered pad, and its mesh mapped into the
same generation box, so training and inference share the camera model. The jittered pad is drawn with equal
probability from $\mathcal{U}[1.07, 1.2]$ or from $1.2\,e^{|n|}$, $n \sim \mathcal{N}(0, 0.3^2)$, capped at $3$, so
that the pad head sees crops that are too tight and too loose.

\begin{figure}[t]
  \centering
  \includegraphics[width=\linewidth]{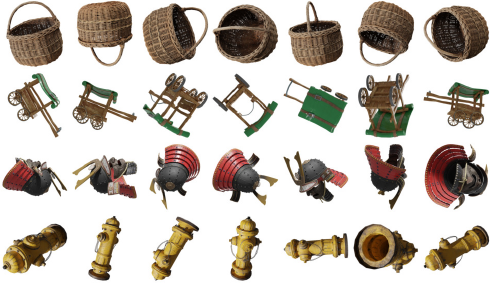}
  \caption{\textbf{Rigid HQ training data.} Four objects (rows), frames $1, 3, 6, 8, 11, 13, 16$ of each object's
    $16$-frame synthesized rigid-body motion, as cropped for training.}
  \label{fig:supp_train_data}
\end{figure}

\paragraph{Rigid HQ.}
Animated assets are few and often of limited geometric and texture quality. To show the model many more high-quality
shapes, we add Rigid HQ: $15$k static objects from Objaverse-XL~\cite{deitke2023objaversexl}, ranked by an aesthetic
score and filtered for textured faces ($\geq 95\%$), texture resolution ($\geq 512$\,px) and mesh size ($\geq 5$k
faces), near-duplicates removed. Each object receives $16$ frames of synthesized rigid-body motion and is rendered like
the animated objects, with the fixed, the exact or a jittered pad. Rigid motion under a fixed camera is equivalent to
multiple views of a static object, and since H-RoPE carries no order, these clips mix with the videos in training
(\cref{tab:rope,fig:supp_train_data}).
\subsection{Frame sampling}
\label{sec:supp:sampling}
A training sample consists of $V$ images of one object, each with its own crop, DINOv3 features and box. We fix the
batch size in images rather than in samples: for each batch, $V$ is drawn uniformly from $\{1,2,4,8,16,20\}$, and each of
the four GPUs is filled with $\mathrm{round}(16\,/\,V)$ samples, so that every training step processes $64$ images
($80$ for $V = 20$). Within a sample, the $V$ images are drawn uniformly without replacement
from the object's clip, not as contiguous or strided windows, so the model sees short and long gaps between frames
alike. Objects and their data variants (static or orbiting camera, each with the fixed, exact or jittered pad) are
sampled uniformly; apart from these variants and the per-image conditioning dropout ($0.1$), there is no augmentation.
In the Rigid HQ ablation of \cref{tab:rope}, a third of the batches come from Rigid HQ.

\FloatBarrier
\section{Evaluation details}
\label{sec:supp:eval}
\subsection{Evaluation datasets}
\label{sec:supp:evaldata}
\paragraph{ActionBench.}
ActionBench~\cite{sabathier2026actionmesh} provides $128$ animated objects, each rendered for $16$ frames at $512^2$ from
one static camera, with the ground truth as surface points tracked over the frames. We use its released frames, masks and
evaluator.

\begin{figure*}[t]
  \centering
  \includegraphics[width=\linewidth]{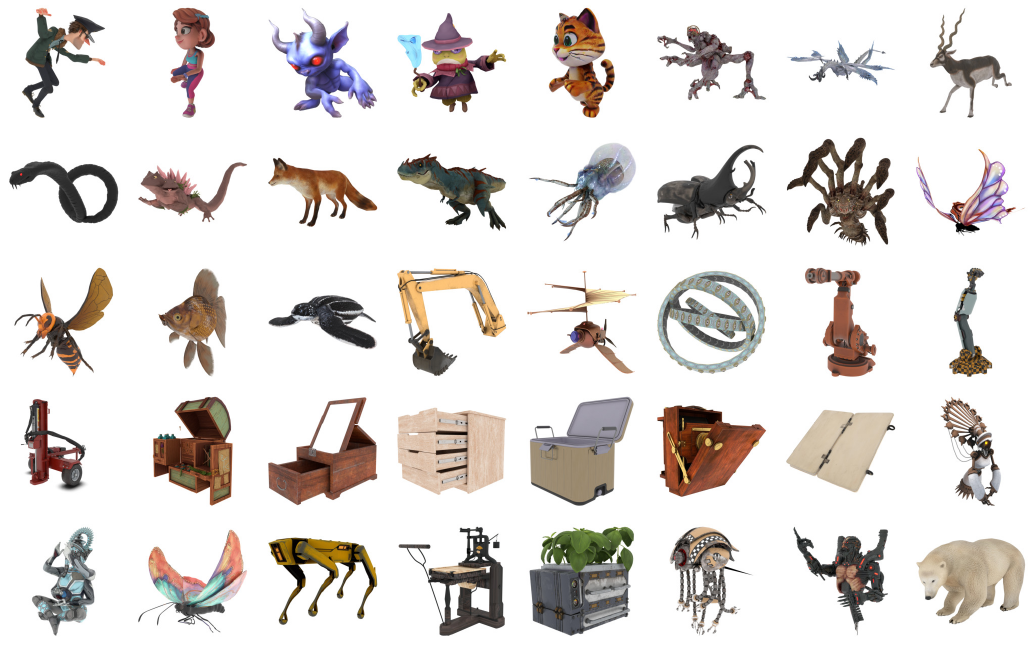}
  \caption{\textbf{Mosaic4DBench.} $40$ of the $128$ objects at frame $9$ of $16$, rendered with the benchmark's camera
    and lighting.}
  \label{fig:supp_m4db}
\end{figure*}

\begin{figure*}[t]
  \centering
  \includegraphics[width=\linewidth]{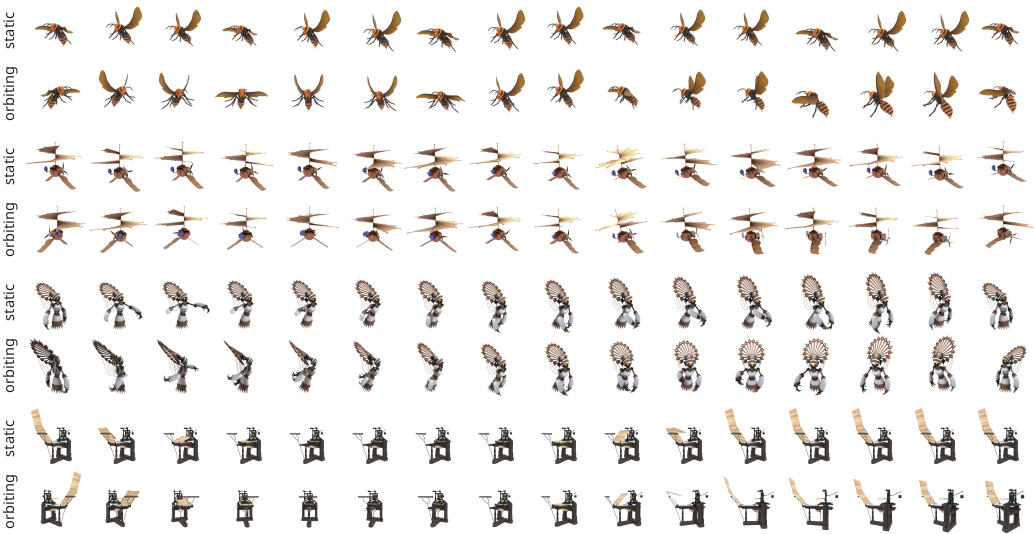}
  \caption{\textbf{Mosaic4DBench.} Four objects, each with all $16$ frames of its static-camera video (top
    row) and of its orbiting-camera video (bottom row). Both versions share the animation and the ground truth; the
    orbiting camera turns by $180^\circ$ over the clip.}
  \label{fig:supp_m4db_detail}
\end{figure*}

\paragraph{Mosaic4DBench.}
\label{sec:supp:m4db}
ActionBench's animations are comparatively simple, with moderate deformations and little translation of the object,
its assets vary in quality, and it is rendered from a single static camera only. To evaluate motion in a more
challenging setting, we build Mosaic4DBench, with more complex deformations, more object movement, high-quality
textures, and both a static and an orbiting camera: $128$ rigged, animated and textured objects from
TexVerse~\cite{zhang2025texverse} with textures of at least $1024$\,px. From a
pool of $18.8$k animated assets we removed near-duplicates, screened the motion, and a vision-language model
selected the final $128$ objects based on qualitative and visual criteria, covering diverse single-object motion across
$13$ categories. Each object is rendered for $16$ frames at $512^2$ in two versions with shared animation and ground truth: from a
static camera with ActionBench's intrinsics and pose (field of view $49.13^\circ$, distance $2.99$, elevation $5^\circ$), and
from a camera orbiting by $180^\circ$ in steps of $12^\circ$; four further views of the first frame serve the multi-view
setting. The ground truth is the animated mesh with $100$k surface points tracked over the $16$ frames, normalized so that
the union bounding box spans $[-1,1]^3$ (\cref{fig:supp_m4db,fig:supp_m4db_detail}).

\subsection{Evaluation protocol}
\label{sec:supp:protocol}
For frame $t$, the prediction $\mathcal{P}_t$ and the ground truth $\mathcal{G}_t$ are $10^5$ surface points each, and
their Chamfer distance is
\begin{equation}
  \mathrm{CD}(\mathcal{P},\mathcal{G}) = \frac{1}{N}\sum_{p\in\mathcal{P}'} d(p,\mathcal{G})
  + \frac{1}{N}\sum_{g\in\mathcal{G}'} d(g,\mathcal{P}),
  \label{eq:supp_cd}
\end{equation}
with $d(\mathbf{x},\mathcal{Y}) = \min_{\mathbf{y}\in\mathcal{Y}}\lVert\mathbf{x}-\mathbf{y}\rVert_2$ and $\mathcal{P}'$,
$\mathcal{G}'$ random subsets of $N{=}10^4$ points. Before scoring, ActionBench's ICP aligns the prediction to the ground
truth with a rotation, a translation and a per-axis scale, $A(\mathbf{x}) = \mathrm{diag}(\mathbf{s})R\mathbf{x} +
\mathbf{t}$, started from the $24$ axis-aligned rotations, keeping the best result. Since this
fit starts at unit scale, each predicted sequence is first brought to the ground-truth scale $[-1,1]^3$ by one uniform
scaling, which leaves its frame-to-frame consistency intact. For the orbiting camera, each predicted frame is rotated
back by the known change of the camera.

\subsection{Metrics}
\label{sec:supp:metrics}
We use ActionBench's evaluator for CD-3D, CD-4D and CD-M and add voxel IoU, F1 and normal consistency. Every metric is
computed per frame, averaged over the $T{=}16$ frames of a clip and then over the $128$ objects of a benchmark.

\paragraph{CD-3D and CD-4D.} CD-3D aligns every frame on its own and measures the shape of each frame; CD-4D aligns the
first frame and holds that alignment for the whole clip, so it also measures drift and inconsistent placement over time:
\begin{equation}
\begin{aligned}
  \text{CD-3D} &= \frac{1}{T}\sum_{t} \mathrm{CD}\big(A_t(\mathcal{P}_t), \mathcal{G}_t\big), \\
  \text{CD-4D} &= \frac{1}{T}\sum_{t} \mathrm{CD}\big(A_1(\mathcal{P}_t), \mathcal{G}_t\big),
\end{aligned}
  \label{eq:supp_cd34}
\end{equation}
where $A_t$ is the alignment fitted on frame $t$.

\paragraph{CD-M.} ActionBench's motion Chamfer distance for outputs with a fixed topology, after the per-frame
alignment $A_t$. Correspondences are fixed once
in the first frame by nearest neighbors, $\pi(p) = \mathrm{NN}_{\mathcal{G}_1}(p_1)$, and then followed through the
clip:
\begin{equation}
\begin{aligned}
  \text{CD-M} = {}&\frac{1}{|\mathcal{P}|}\sum_{p}\frac{1}{T}\sum_{t}\lVert p_t - g_{\pi(p),t}\rVert_2 \\
  {}+{} &\frac{1}{|\mathcal{G}|}\sum_{g}\frac{1}{T}\sum_{t}\lVert g_t - p_{\pi'(g),t}\rVert_2 ,
\end{aligned}
  \label{eq:supp_cdm}
\end{equation}
with $\pi'$ the reverse assignment; the predicted samples move with their faces.

\paragraph{Voxel IoU.} After the per-frame alignment $A_t$ of CD-3D, both point sets are voxelized in a $64^3$ grid. Dilated by one voxel
and filled, they become solid volumes $V^{\mathcal{P}}_t$ and $V^{\mathcal{G}}_t$, and
\begin{equation}
  \mathrm{IoU} = \frac{1}{T}\sum_t \frac{|V^{\mathcal{P}}_t \cap V^{\mathcal{G}}_t|}{|V^{\mathcal{P}}_t \cup V^{\mathcal{G}}_t|}.
  \label{eq:supp_iou}
\end{equation}

\paragraph{F1.} After the per-frame alignment $A_t$, precision is the share of predicted points within $\tau = 0.02$ of the ground truth ($1\%$ of the box
side), recall the share of ground-truth points within $\tau$ of the prediction, and F1 their harmonic mean.

\paragraph{Normal consistency.} NC measures whether the predicted surface is oriented like the ground truth. After the
per-frame alignment $A_t$, every point is matched to its nearest neighbor $\mathrm{NN}(\cdot)$ in the other set, and the
absolute cosine between the two unit normals is averaged in both directions,
\begin{equation}
  \mathrm{NC} = \frac{1}{2|\mathcal{P}|}\sum_{p} \big|\mathbf{n}_p^\top \mathbf{n}_{\mathrm{NN}(p)}\big|
              + \frac{1}{2|\mathcal{G}|}\sum_{g} \big|\mathbf{n}_g^\top \mathbf{n}_{\mathrm{NN}(g)}\big| .
  \label{eq:supp_nc}
\end{equation}
The absolute value ignores flipped normals, so NC rates the orientation of the surface rather than the direction its faces
point; it is $1$ when all matched normals are parallel.

\paragraph{EPE and PCK@8.} These measure the 2D motion of the surface in the input video (\cref{tab:fixed_topology}).
$3000$ ground-truth points visible in the first frame are attached to the first predicted mesh by casting the ray
through their pixel, carried with their barycentric coordinates through the clip and projected into the $512^2$ input
frames. Where the ground-truth point is visible (inside the input mask and passing a depth test), the end-point error is
the pixel distance to its true projection; EPE is the median end-point error over all visible points in frames $2,\dots,T$ of a clip and PCK@8 the share
of errors below $8$\,px, both averaged over clips.

\subsection{Baselines}
\label{sec:supp:baselines}
Every method receives the same $16$ RGBA frames at $512^2$ per clip (Mesh4D takes six of them, see below) and runs with
its released code, checkpoint and default configuration. Helix4D~\cite{yenphraphai2026helix4d} is not evaluated because its code is not
released. Each predicted sequence is scaled uniformly about the center of its union bounding box
to the ground-truth box $[-1,1]^3$ (\cref{sec:supp:protocol}).
\paragraph{\trellis~\cite{xiang2025trellis2}.} The released model at resolution $1024$, applied to each frame on its
own: every frame is cropped to its own alpha, all frames share the same initial noise, and the meshes are placed at the
origin.
\paragraph{\pixalthreed~\cite{pixal3d2026}.} The released model at resolution $1024$, applied per frame with its own
crop and its own MoGe-2 field of view. All frames share the same initial noise.
\paragraph{Motion 3-to-4~\cite{chen2026motion324}.} The released checkpoint, which takes the frames as a video: it
reconstructs a reference mesh from the first frame with Hunyuan3D~\cite{zhao2025hunyuan3d} and then predicts the
motion of this mesh over the clip.
\paragraph{\actionmesh~\cite{sabathier2026actionmesh}.} The released model with its default configuration, given all $16$ frames with their alpha masks.
\paragraph{\sculptfourd~\cite{yin2026sculpt4d}.} The released checkpoint with its $16$-frame configuration, on frames
composited on white.
\paragraph{Mesh4D~\cite{jiang2026mesh4d}.} The released model with its Hunyuan3D-2.1~\cite{hunyuan2025hunyuan3d21}
backbone. Mesh4D is trained on six keyframes, so we pass frames $\{1, 4, 7, 10, 13, 16\}$ and interpolate the vertices
linearly in between.
\paragraph{SS4D~\cite{li2025ss4d}.} The released checkpoint; it outputs 3D Gaussians per frame. For the metrics, we
follow Lift4D~\cite{litman2026lift4d}: each frame is rendered from $16$ views on a Fibonacci sphere, and the pixels with
opacity above $0.5$ are back-projected with their rendered depth into one point set with normals.

\FloatBarrier
\section{More visual results}
\label{sec:supp:visual}

\subsection{Synthetic benchmarks}
\label{sec:supp:sota}
\begin{figure*}[p]
  \centering
  \includegraphics[width=\linewidth]{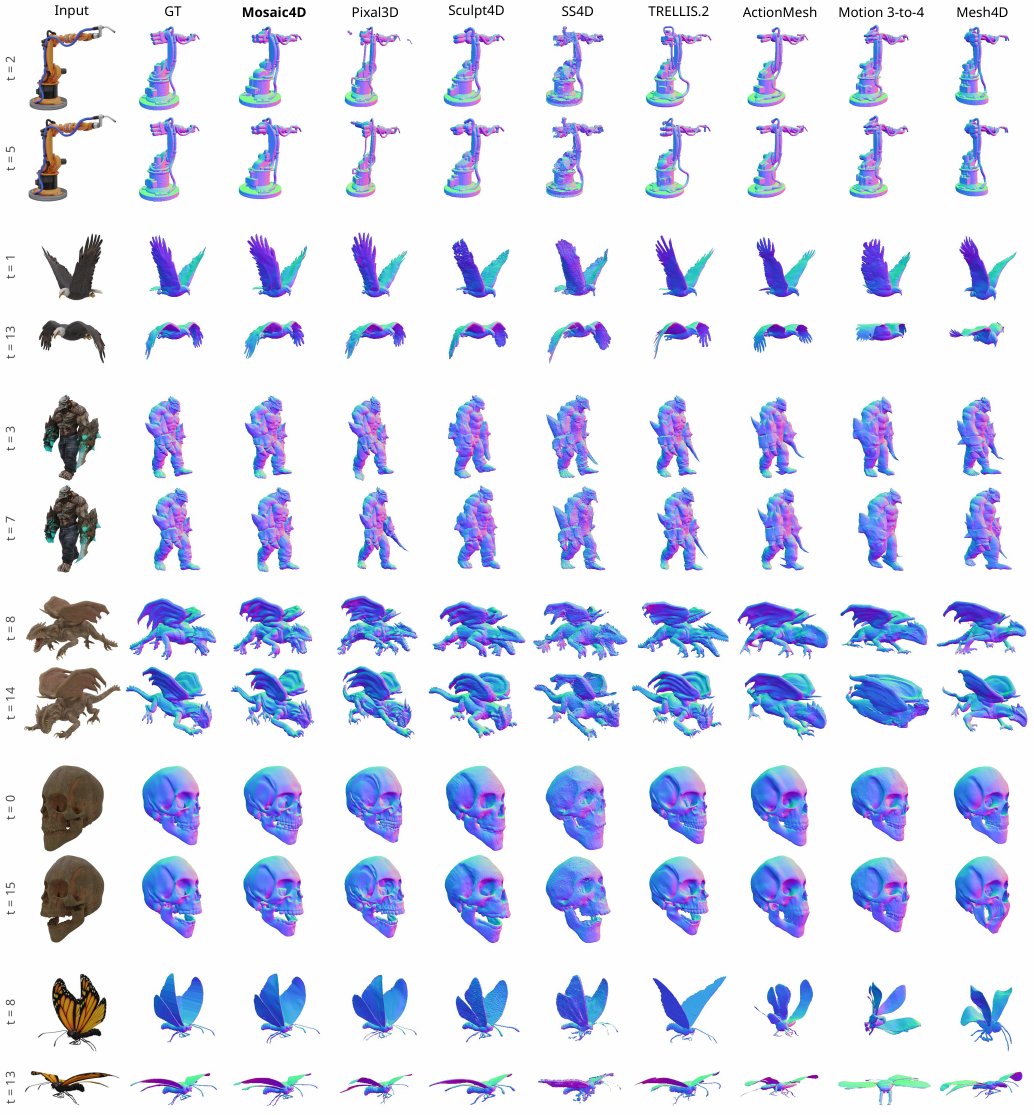}
  \caption{\textbf{Qualitative comparison on ActionBench.} Six objects at two time steps each. From left to right:
    the input frame, the ground truth, \ours and the baselines of \cref{tab:baselines}. All results are rendered as normals
    from a side view, $90^\circ$ from the input camera. Within an object, all methods share one camera, crop and scale,
    and each prediction is placed by the per-frame alignment of CD-3D.}
  \label{fig:supp_sota_ab}
\end{figure*}

\begin{figure*}[p]
  \centering
  \includegraphics[width=\linewidth]{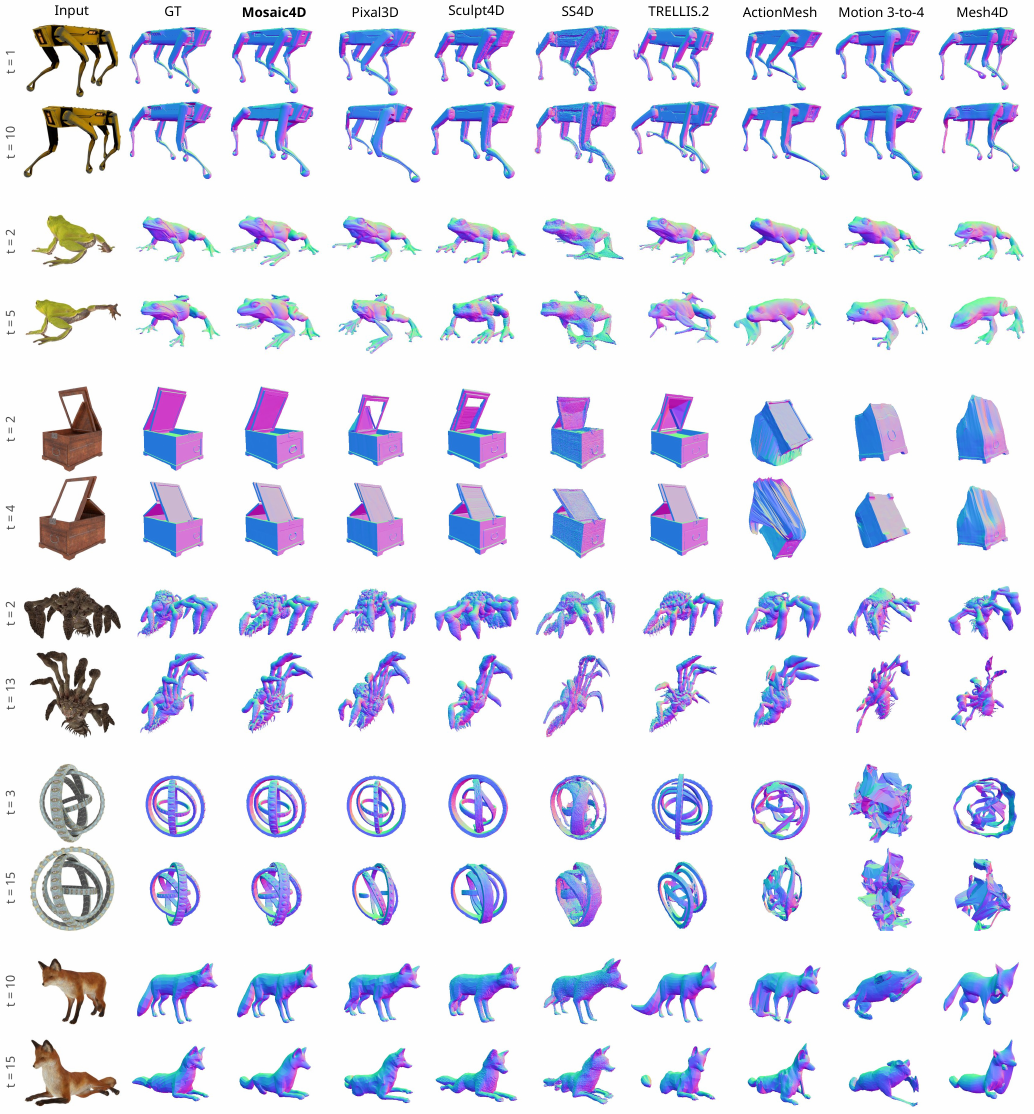}
  \caption{\textbf{Qualitative comparison on Mosaic4DBench, static camera.} As in \cref{fig:supp_sota_ab}, on six
    objects of Mosaic4DBench seen from a static camera.}
  \label{fig:supp_sota_static}
\end{figure*}

\begin{figure*}[p]
  \centering
  \includegraphics[width=\linewidth]{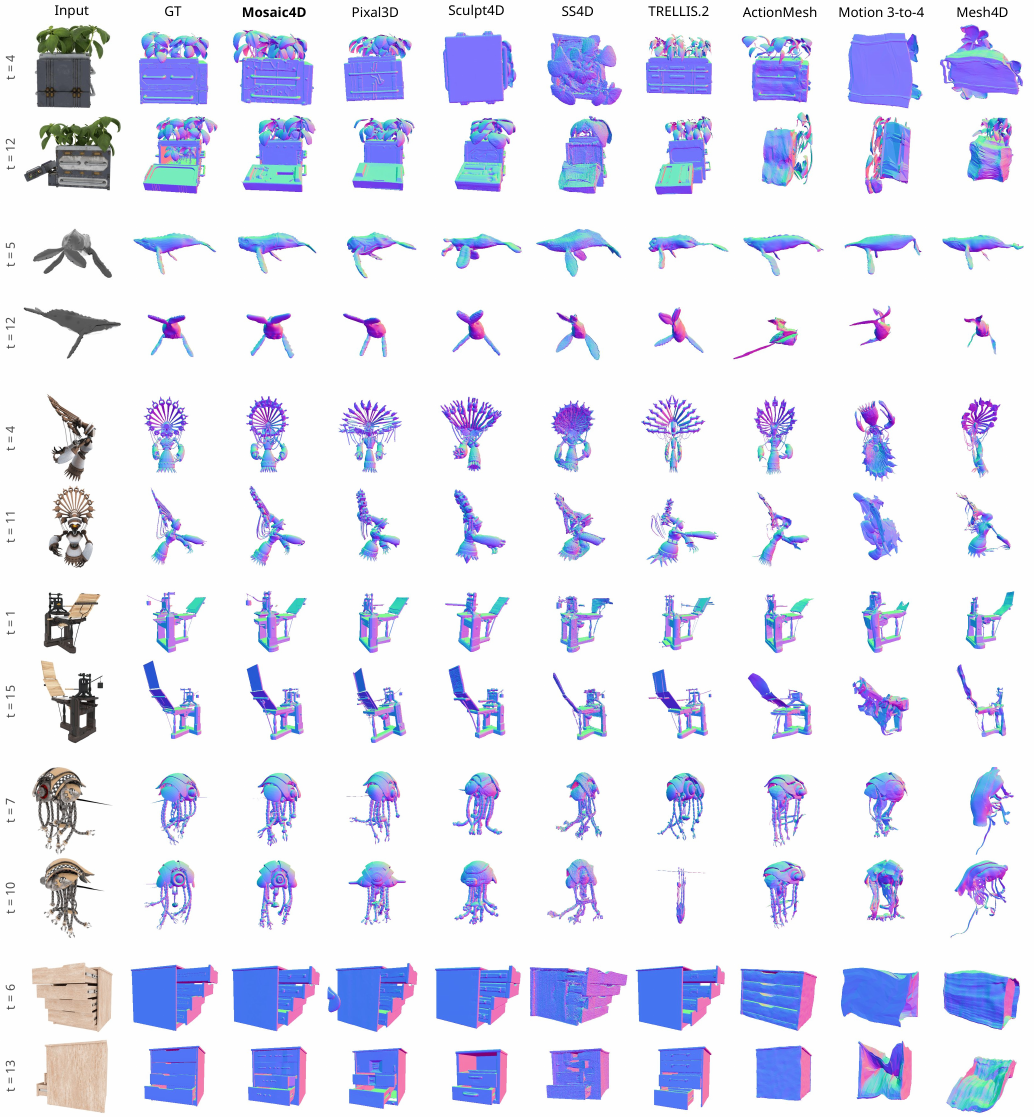}
  \caption{\textbf{Qualitative comparison on Mosaic4DBench, orbiting camera.} As in \cref{fig:supp_sota_ab}, on six
    objects of Mosaic4DBench seen from a camera that orbits the object by $180^\circ$ over the clip.}
  \label{fig:supp_sota_orbit}
\end{figure*}

\Cref{fig:supp_sota_ab,fig:supp_sota_static,fig:supp_sota_orbit} compare \ours with all baselines of
\cref{tab:baselines} on six objects per benchmark and camera, seen from $90^\circ$ to the side so that the unseen side
is visible. \ours is more temporally consistent, aligns better with the ground truth and keeps fine details.

\subsection{Real-world videos}
\label{sec:supp:davis}
\begin{figure*}[p]
  \centering
  \includegraphics[width=\textwidth]{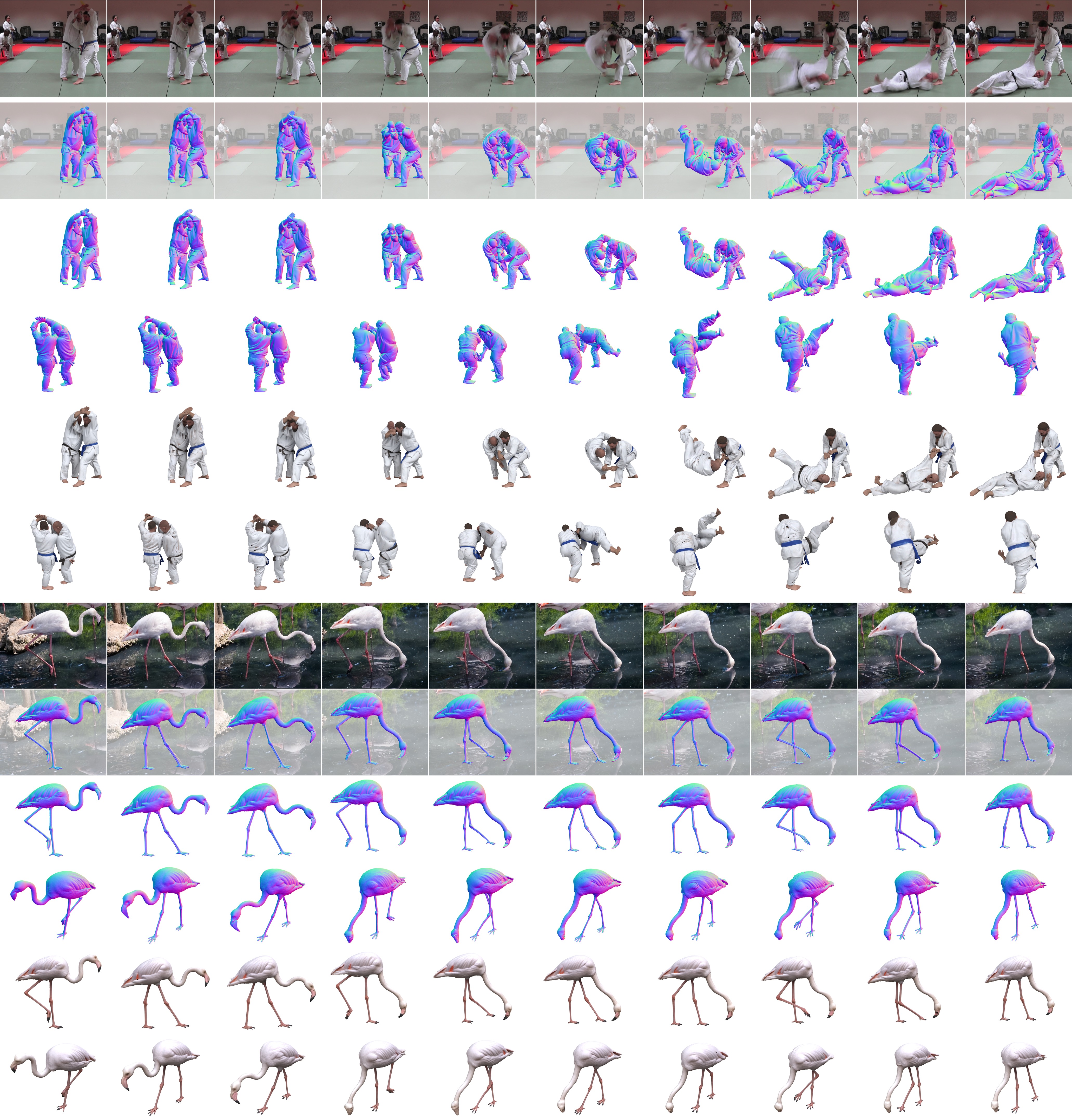}
  \caption{\textbf{Real-world videos (DAVIS):} \textit{judo} and \textit{flamingo} (top to bottom), $10$ of the
    $16$ frames of each clip, left to right. For each clip, the first row shows the input frames and the second our
    normals overlaid on them; since every box is ray-anchored to its frame, the mesh aligns with the image. The remaining
    rows show our normals in the input view and from a novel view ($135^\circ$ around, from above), and our textured mesh
    from both views.}
  \label{fig:supp_davis}
\end{figure*}

\begin{figure*}[p]
  \centering
  \includegraphics[width=\textwidth]{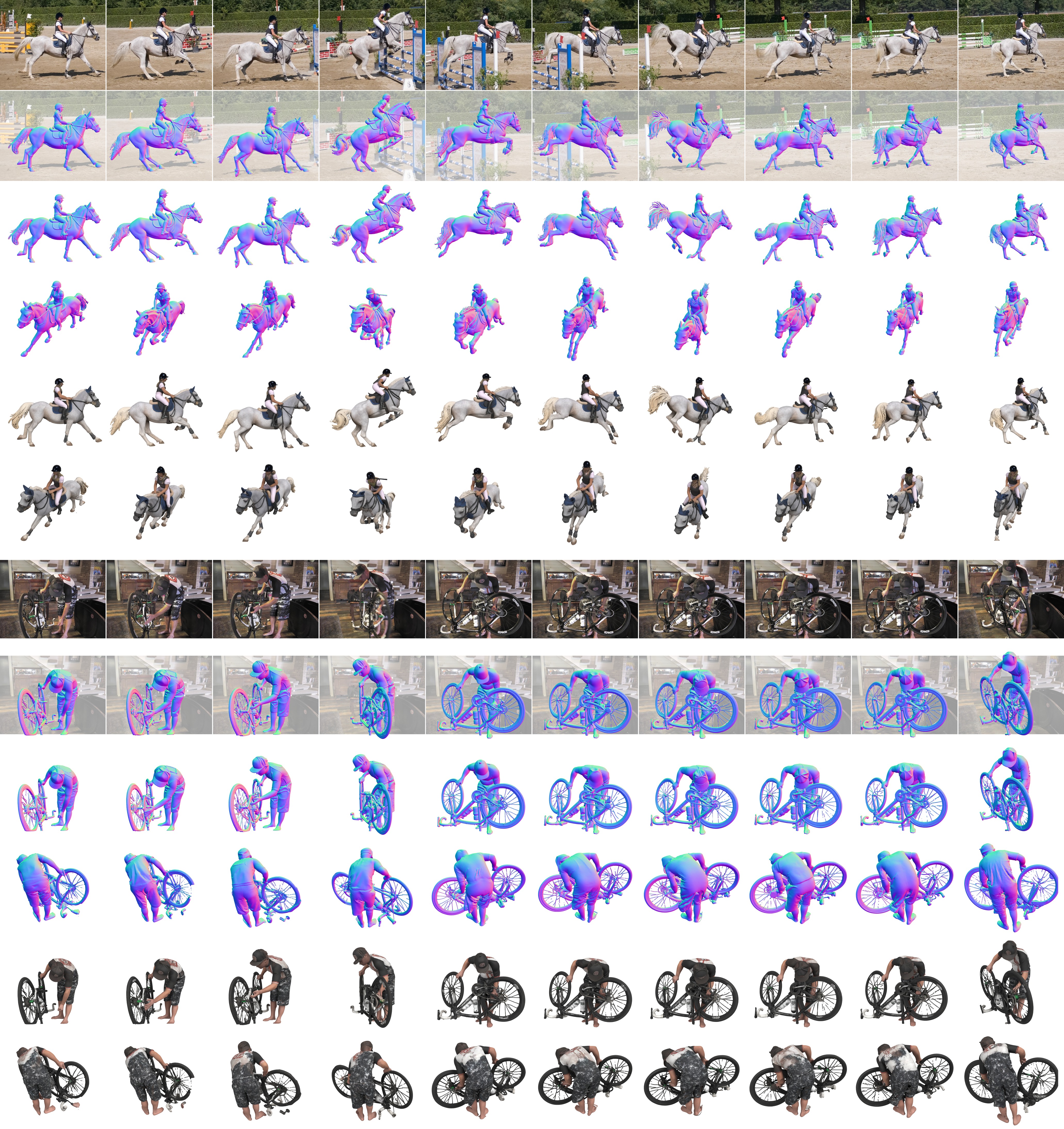}
  \caption{\textbf{Real-world videos (DAVIS):} \textit{horsejump-low} and \textit{bike-packing}, as in
    \cref{fig:supp_davis}.}
  \label{fig:supp_davis_b}
\end{figure*}

\begin{figure*}[p]
  \centering
  \includegraphics[width=\textwidth]{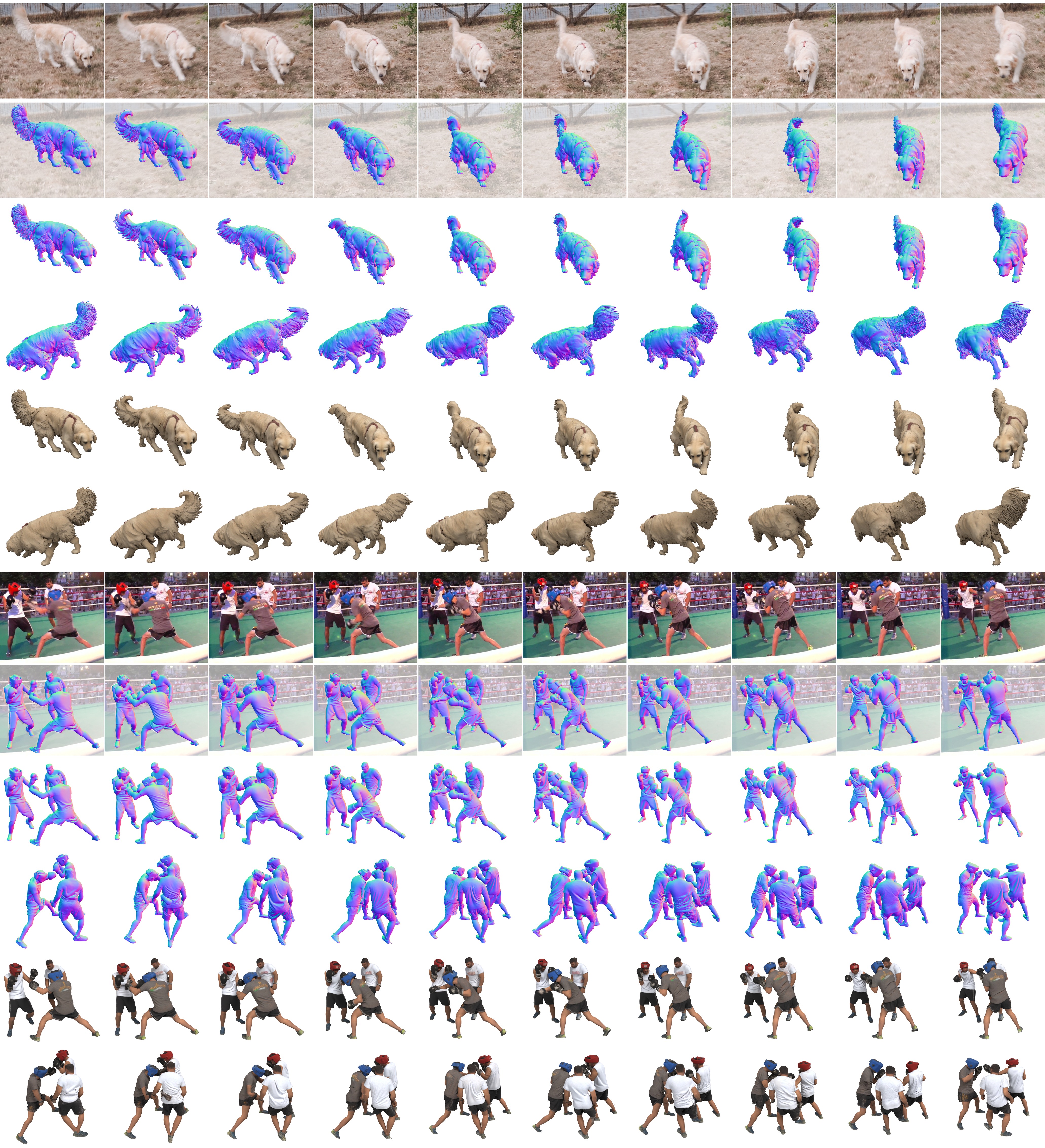}
  \caption{\textbf{Real-world videos (DAVIS):} \textit{dog} and \textit{boxing-fisheye}, as in \cref{fig:supp_davis}.}
  \label{fig:supp_davis_c}
\end{figure*}

\Cref{fig:supp_davis,fig:supp_davis_b,fig:supp_davis_c} show \ours on six DAVIS~\cite{pont2017davis} videos, completed as
in \cref{sec:supp:scenepipe}, as normals and textured meshes from the input camera and from above and behind. \ours
extends to real-world videos: it reconstructs complex deformations, including interactions of several objects, with
detailed surfaces, and both geometry and texture stay consistent across the frames.


\clearpage

%% file: tables/variants/supp_aggregation_compact.tex
\begin{table}[t]
  \centering
  \caption{\textbf{Image conditioning and joint attention.} Four structure generators with the same transformer architecture, training data and schedule ($10$k steps), which differ only in how the image features enter the voxels (cross-attention to all image tokens, as in \trellis, or ray-anchored projection, as in \ours) and in whether the frames are generated per frame or jointly (\cref{sec:supp:arch}). The last row is the design of \ours; the final model is in \cref{tab:baselines}.}
  \label{tab:supp_aggregation_mech}
  \scriptsize
  \setlength{\tabcolsep}{1.5pt}
  \begin{tabular}{@{}l cc cc cc@{}}
    \toprule
    & \multicolumn{2}{c}{ActionBench} & \multicolumn{2}{c}{M4DB static} & \multicolumn{2}{c}{M4DB orbit} \\
    \cmidrule(l{2pt}r{2pt}){2-3} \cmidrule(l{2pt}r{2pt}){4-5} \cmidrule(l{2pt}r{2pt}){6-7}
    Method & CD-3D$\downarrow$ & CD-4D$\downarrow$ & CD-3D$\downarrow$ & CD-4D$\downarrow$ & CD-3D$\downarrow$ & CD-4D$\downarrow$ \\
    \midrule
    Cross-attn. (per frame) & 0.049 & 0.092 & 0.058 & 0.144 & 0.062 & 0.205 \\
    Cross-attn. (joint) & 0.046 & \underline{0.082} & 0.054 & 0.136 & \underline{0.051} & 0.187 \\
    Ray-anchored (per frame) & \underline{0.041} & 0.083 & \underline{0.051} & \underline{0.134} & 0.056 & \underline{0.183} \\
    Ray-anchored (joint) & \textbf{0.038} & \textbf{0.073} & \textbf{0.046} & \textbf{0.123} & \textbf{0.043} & \textbf{0.173} \\
    \bottomrule
  \end{tabular}
\end{table}